\documentclass[11pt,letterpaper]{article}
\usepackage[letterpaper,margin=1in]{geometry}
\usepackage[utf8]{inputenc}
\usepackage[T1]{fontenc}
\usepackage{amsmath}
\usepackage{amsthm}
\usepackage{mathptmx}
\usepackage{amssymb}
\usepackage[scaled=0.9]{helvet}

\usepackage{microtype}
\usepackage{booktabs}
\usepackage{array}
\usepackage{tabularx}
\usepackage{enumitem}
\usepackage{xcolor}
\usepackage{tikz}
\usepackage{pgfplots}
\pgfplotsset{compat=1.15}
\usetikzlibrary{arrows.meta,positioning,calc,fit,backgrounds,shapes.geometric,decorations.pathreplacing,decorations.markings,angles,quotes}
\usepackage{placeins}
\usepackage{caption}
\usepackage{titlesec}
\usepackage[numbers,sort&compress]{natbib}
\usepackage[colorlinks=true,linkcolor=blue!45!black,citecolor=blue!45!black,urlcolor=blue!45!black]{hyperref}
\usepackage[capitalise,noabbrev,nameinlink]{cleveref}

\titleformat{\paragraph}[runin]{\normalfont\normalsize\bfseries}{}{0pt}{}[.]
\titlespacing*{\paragraph}{0pt}{1.4ex plus 0.4ex minus 0.2ex}{0.6em}

\newtheorem{theorem}{Theorem}
\newtheorem{proposition}{Proposition}
\theoremstyle{remark}
\newtheorem{remark}{Remark}

\definecolor{solverblue}{HTML}{3B6AA8}
\definecolor{loopred}{HTML}{C0504D}
\definecolor{hiorange}{HTML}{D9822B}
\definecolor{okgreen}{HTML}{4F9A6B}

\newcommand{\sysname}{Ramulux}
\newcommand{\Ustar}{U_{*}}

\tikzset{
  figfont/.style={font=\sffamily\footnotesize},
  smallfont/.style={font=\sffamily\scriptsize},
  flowarrow/.style={-{Stealth[length=2.4mm,width=1.9mm]}, line width=0.9pt, draw=black},
  claim/.style={circle, draw=solverblue!85!black, fill=solverblue!16, minimum size=4.6mm, inner sep=0pt, line width=0.75pt},
  openclaim/.style={claim, fill=white, densely dashed},
  closing/.style={claim, fill=solverblue!85!black, text=white},
  treeedge/.style={draw=solverblue!60!black, line width=0.75pt},
}

\tikzset{
  tnode/.style={draw=solverblue!80!black, minimum size=5.3mm, inner sep=0pt, fill=solverblue!12, line width=0.75pt, font=\sffamily\scriptsize},
  tup/.style={tnode, circle},
  tlo/.style={tnode, rectangle},
  tsh/.style={tnode, diamond, minimum size=6.9mm},
  tcl/.style={fill=solverblue!85!black, text=white},
  top/.style={fill=white, densely dashed},
  trt/.style={double, double distance=1.2pt},
  ttr/.style={draw=black, line width=0.75pt},
  tlab/.style={anchor=west, font=\sffamily\scriptsize, inner sep=1pt},
}

\newcommand{\repourl}{\mbox{\url{https://github.com/MoGuanlin/ramulux}}}

\title{\textbf{\sysname: A Multi-Agent System for Long-Horizon Research}\thanks{An earlier version of this paper used the name Ramulus.}}
\author{Guanlin Mo$^{1,\dagger}$ \qquad Kangke Cheng$^{1,\dagger}$ \qquad Hu Ding$^{1,*}$\\[6pt]
\normalsize $^{1}$University of Science and Technology of China, Hefei, China\\[2pt]
\small \texttt{moguanlin@mail.ustc.edu.cn}\qquad \texttt{ke314159@mail.ustc.edu.cn}\qquad \texttt{huding@ustc.edu.cn}\\[2pt]
\small $^{\dagger}$Equal contribution.\qquad $^{*}$Corresponding author.}
\date{}

\begin{document}
\setcounter{footnote}{2}
\maketitle

\begin{abstract}
\noindent
Hard research problems are solved over the long term, whereas an agent built on a large language model works within a single session: its judgment degrades as the session grows, and its work ends with the session. We present \sysname, a multi-agent system that serves as infrastructure for long-horizon research. \sysname\ keeps a line of research in a tree of claims that an ordinary program maintains, so the research outlives every agent that works on it. Starting from the published bounds, 1.5932 and 1.5949, one campaign of \sysname\ determined the worst-case stretch factor of planar Delaunay triangulations, a problem that had been open for nearly four decades: the value is exactly $1.5934986\ldots$ A further campaign was not allowed to reduce triangulations to chains of disks, the approach behind the best bounds since 2011, and it proved the same value directly on triangulations. Both proofs are formalized in Lean~4, and their numerical steps are verified with interval arithmetic. Campaigns also connect into longer lines of research: a campaign can continue from the claims that an earlier campaign established, and it can start from a question that \sysname\ itself posed and assessed. One such question grew into a complete study that certifies, query by query, what a dense retrieval index cannot retrieve.

\medskip\noindent\textbf{Code and proofs:} \repourl
\end{abstract}

\section{Introduction}
\label{sec:intro}

Hard research problems are solved over the long term. The answer to a question that has been open for decades usually comes at the end of a line of research: a sequence of partial results, each built on the ones before it, to which different people contribute over many years. Agents built on large language models have recently begun to produce results at research level. In mathematics and theoretical computer science, one agent resolved 9 of 353 open Erd\H{o}s problems~\cite{tsoukalas2026nexus}, another answered about 200 of 3,800 open questions extracted from research papers~\cite{zamecnik2026bolzano}, and several others have proved new theorems~\cite{feng2026aletheia,liu2026danus,cai2026cogentic,zhao2026loopgt}. In biomedicine, agents have proposed hypotheses that laboratory experiments later supported~\cite{gottweis2026coscientist,ghareeb2026robin}. The next question is whether such agents can carry a line of research over a long horizon, through the hundreds of dependent steps that a hard problem takes. We call this task \textbf{long-horizon research}.

The stretch factor of Delaunay triangulations shows what a line of research looks like. A Delaunay triangulation joins a finite set of points in the plane into triangles whose circumcircles contain no point of the set in their interior. Its stretch factor is the largest ratio, over all pairs of points, between the length of the shortest path along its edges and the straight-line distance. The open problem is to determine the worst-case stretch factor, that is, the smallest number that the stretch factor of no Delaunay triangulation exceeds. Many constructions of geometric networks are built on Delaunay triangulations and inherit this number in their guarantees~\cite{bosesmid2013}. Dobkin, Friedman and Supowit proved in 1987 that this number is at most 5.08~\cite{dobkin1990}. This upper bound was lowered to 2.42 in 1989~\cite{keil1992} and to 1.998 in 2011~\cite{xia2013}, and we recently lowered it to 1.5949~\cite{mo2026delaunay}. Lower bounds came from constructions of point sets. A construction of 1989 gave $\pi/2\approx 1.5708$~\cite{chew1989}, which was widely believed to be the answer for twenty years, until constructions of 2009 and 2011 reached 1.5846~\cite{bose2011} and 1.5932~\cite{xiazhang2011}. The problem remained open for nearly four decades~\cite{xia2013,bosesmid2013}.

A line of research needs continuity. Each result starts from what earlier work established. In the Delaunay line, for example, Xia proved the bound 1.998 in 2011 by studying chains of disks, which model the circumcircles that lie between two points of a triangulation~\cite{xia2013}. Fifteen years later, our proof of the bound 1.5949 started from the same chains~\cite{mo2026delaunay}. Someone must therefore keep track of what has been established, which approaches have failed, and what remains to be proved. A single agent cannot do this for long. The authors of Kosmos, a system that runs for up to 12 hours, write that all such agents are limited in the number of actions they can take before they lose coherence~\cite{mitchener2025kosmos}. An evaluation on research tasks derived from 30 papers found that the critical judgment of agents and their detection of anomalies degrade during long interactions~\cite{cui2026inquitree}. In more than 25,000 runs of scientific agents, evidence was ignored in 68\% of the traces, and beliefs were revised after a refutation in only 26\%~\cite{riosgarcia2026reasoning}. Moreover, the work of an agent ends with its session. Passing results from one agent to the next is not enough by itself, because the results that are passed on must be correct. In an instrumented multi-agent proof search, 24 of the 93 lemmas in the shared library had been extracted from arguments that the reviewers of the system had rejected~\cite{xu2026vivalavida}.

A line of research also needs a beginning, that is, a question worth years of effort. Language models can supply candidate questions in large numbers. One agent generated 665 research problems in differential geometry, many of which experts found to be unknown and of research value~\cite{chen2026problems}. In a study with more than 100 researchers in natural language processing, the ideas generated by a language model were judged more novel than the ideas written by experts~\cite{si2024ideas}. The difficulty is to tell which candidates are worth the effort, and the statement of a question says little about this. When 43 researchers each spent more than 100 hours carrying out randomly assigned ideas, the review scores of the generated ideas fell significantly more than those of the expert ideas on every metric~\cite{si2025gap}. When 13 experts looked for sources, they found that 24\% of 50 generated research documents were paraphrased or largely borrowed from existing work~\cite{gupta2025plagiarism}. Judgments made before any attempt are also unstable. The ratings that 63 researchers gave to the same idea on two occasions agreed only moderately~\cite{zhang2025drift}.

\subsection{Our approach}
\label{sec:approach}

\begin{figure}[t]
\centering
\begin{tikzpicture}[figfont, x=1cm, y=1cm,
  small/.style={font=\sffamily\scriptsize},
  head/.style={font=\sffamily\footnotesize\bfseries, anchor=north west, inner sep=0pt},
  start/.style={rounded corners=2pt, line width=0.8pt, minimum height=1.12cm, align=center, inner xsep=2pt, inner ysep=2pt, font=\sffamily\scriptsize},
  cone/.style={draw=black}, ctwo/.style={draw=solverblue!85!black}, cthree/.style={draw=loopred!80!black},
  link/.style={line width=0.9pt, -{Stealth[length=2.0mm,width=1.6mm]}},
  dot/.style={claim, minimum size=3.3mm}, odot/.style={openclaim, minimum size=3.3mm}]
\node[head] at (0,4.25) {A campaign starts from};
\node[start, cone, fill=black!4, minimum width=3.76cm] (s1) at (1.88,3.22) {\textbf{A question from the literature}\\ published results as\\ accepted sources};
\node[start, ctwo, fill=solverblue!9, minimum width=3.76cm] (s2) at (1.88,1.88) {\textbf{Claims of an earlier campaign}};
\node[start, cthree, fill=loopred!6, minimum width=3.76cm] (s3) at (1.88,0.54) {\textbf{A question posed by \sysname}\\ from one paragraph on a topic};
\draw[draw=solverblue!85!black, fill=solverblue!4, rounded corners=3pt, line width=0.9pt] (4.42,-0.02) rectangle (11.10,4.38);
\node[head, text=solverblue!85!black] at (4.56,4.25) {A campaign};
\node[draw=black, fill=black!7, rounded corners=2pt, line width=0.8pt, text width=1.62cm, minimum height=1.90cm, align=center, inner sep=2.5pt, font=\sffamily\scriptsize] (engine) at (5.50,2.42) {\textbf{Engine}\\[2pt] an ordinary program, the only writer of the tree};
\node[draw=solverblue!85!black, fill=white, rounded corners=2pt, line width=0.8pt, minimum width=6.40cm, minimum height=0.54cm, align=center, inner sep=2pt, font=\sffamily\scriptsize] (agents) at (7.76,0.42) {\textbf{Agents} propose, prove, check and decide};
\node[small, anchor=south] at (9.33,3.63) {\textbf{Research tree}};
\node[draw=solverblue!85!black, fill=white, line width=0.75pt, minimum size=3.4mm, inner sep=0pt] (r) at (7.65,2.42) {};
\foreach \n/\x/\y in {a1/8.33/3.41, a2/8.96/3.41, a3/9.59/3.41, b1/8.33/2.75, b2/8.96/2.75, b3/9.59/2.75, b4/10.22/2.75, c1/8.33/2.09, c2/8.96/2.09, d1/8.33/1.43, d2/8.96/1.43}
  {\node[dot] (\n) at (\x,\y) {};}
\node[closing, minimum size=3.8mm] (b5) at (10.83,2.75) {};
\node[odot] (d3) at (9.59,1.43) {};
\foreach \a/\b in {a1/a2, a2/a3, b1/b2, b2/b3, b3/b4, b4/b5, c1/c2, d1/d2, d2/d3} {\draw[treeedge] (\a) -- (\b);}
\foreach \a in {a1, b1, c1, d1} {\draw[treeedge] (r.east) -- (\a.west);}
\node[small, anchor=west, inner sep=2.5pt] at (d3.east) {open};
\node[small, anchor=south east, inner sep=0pt] at (11.0,3.02) {closure};
\draw[flowarrow] (engine.east) -- node[above, small, inner sep=1.5pt, pos=0.44, yshift=1.2pt] {writes} (r.west);
\draw[flowarrow] (engine.south |- agents.north) -- node[right, small, inner sep=2.5pt] {reports} (engine.south);
\node[head] at (11.82,4.25) {Results in this paper};
\node[start, cone, fill=white, minimum width=4.16cm] (t1) at (13.90,3.22) {\textbf{Exact stretch factor} $C_D=\Ustar$\\ of Delaunay triangulations\\ \cref{sec:campaign}};
\node[start, ctwo, fill=white, minimum width=4.16cm] (t2) at (13.90,1.88) {\textbf{The same value}\\ by campaigns in relay\\ \cref{sec:continuing}};
\node[start, cthree, fill=white, minimum width=1.84cm] (t3) at (12.74,0.54) {\textbf{Ten posed}\\ \textbf{questions}\\ \cref{sec:posing}};
\node[start, cthree, fill=white, minimum width=2.20cm] (t4) at (14.88,0.54) {\textbf{A complete study}\\ CapCert\\ \cref{sec:capcert}};
\foreach \a/\c in {s1/cone, s2/ctwo, s3/cthree} {\draw[link, \c] (\a.east) -- (4.40,0 |- \a.east);}
\foreach \a/\c in {t1/cone, t2/ctwo, t3/cthree} {\draw[link, \c] (11.12,0 |- \a.west) -- (\a.west);}
\draw[draw=solverblue!85!black, line width=2.0pt, rounded corners=5pt, -{Stealth[length=3.4mm,width=2.9mm]}] (7.76,-0.02) -- (7.76,-0.50) -- (-0.42,-0.50) -- (-0.42,1.88) -- (s2.west);
\node[font=\sffamily\footnotesize\bfseries, text=solverblue!85!black, anchor=south, inner sep=2pt] at (4.09,-0.47) {established claims};
\end{tikzpicture}
\caption{\sysname\ as infrastructure: from the three starting points of a campaign to the results of this paper.}
\label{fig:overview}
\end{figure}
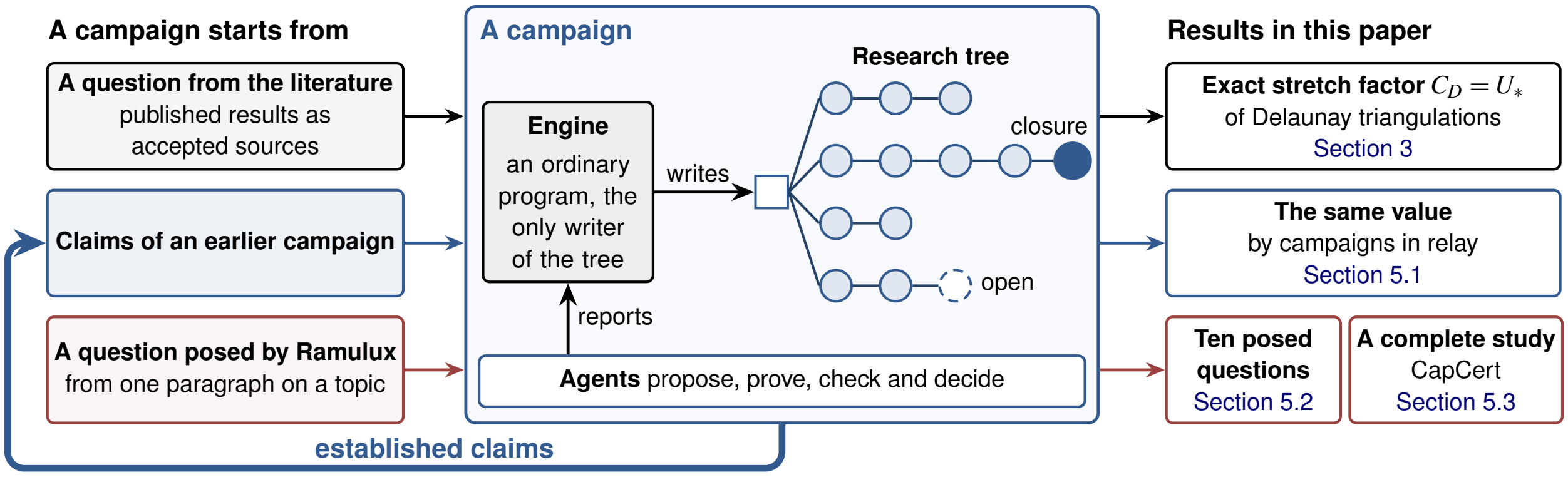

We present \sysname, a multi-agent system that serves as infrastructure for long-horizon research (\cref{fig:overview}). \sysname\ meets the two needs above. For continuity, it stores a line of research in a \textbf{research tree}, so that no agent has to remember the line. For a beginning, it poses research questions itself, and it assesses each question after a first attempt to answer it.

The root of the research tree holds the question under study. Every other node holds one claim, the evidence for the claim and its status. A new claim is attached below the claim on which it builds. Along a path through the tree, each claim therefore builds on the one before it, and we call such a path a \textbf{route}.

Agents explore the question on this tree, and we call one such exploration a \textbf{campaign}. Every task of a campaign goes to a new agent, which reads the part of the tree that its task needs, submits a report and ends. One agent proposes the next claim of a route, a second agent writes a proof of this claim, and a third agent tries to refute the proof. The claim counts as established only if the proof passes this check. A further agent then reads the tree and decides how the route continues: it extends the route by one claim, returns to an earlier node and opens a different route there, or ends the route.

The agents do not write to the tree. They submit their reports to an ordinary program, which contains no language model and is the only writer of the tree. We call this program the \textbf{engine}. The engine accepts a report only if the report follows the rules of the campaign, and some of these rules keep a long campaign directed at its question. For example, an agent reviews the whole route at every third claim. In the campaign of \cref{sec:chains}, one route had just lowered the upper bound from 1.5949 to 1.5936. The agent that reviewed this route judged that further steps of the same kind would gain little. It returned to the root and opened a new route there, and the second claim of the new route completed the proof. The condition under which the question counts as closed is also written down before the campaign starts. We call it the \textbf{closure condition}, and the engine closes the question only when an established claim meets it.

Because the tree and these rules are kept outside the agents, the research does not depend on how long one agent can work. It also does not end with one campaign. A campaign starts from a question, a closure condition and a list of \textbf{accepted sources}, the results that it may use without proof. It can start in three ways (\cref{fig:overview}). The question can come from the literature, with published results as the accepted sources. The two campaigns on the stretch factor reported below started in this way, from the published bounds. The accepted sources can also include claims that an earlier campaign established, so that the new campaign continues the earlier one. Finally, the question can be one that \sysname\ itself has posed.

To pose questions, \sysname\ starts from one paragraph in which the user describes a topic. It surveys the literature on the topic and proposes candidate questions. It then gives each selected question a first attempt of bounded size, which can be a short campaign, and independent agents check the outcome of the attempt. Further agents then assess the impact, novelty and feasibility of the question, and they read the record of the attempt together with the statement of the question. The user chooses among the assessed questions, and a chosen question becomes the root of a new research tree. The study of dense retrieval reported below began in this way.

\subsection{Our results}
\label{sec:results}

We report campaigns from each of the three starting points (\cref{tab:overview}).

\begin{table}[t]
\centering
\caption{The campaigns reported in this paper, by starting point.}
\label{tab:overview}
\small
\begin{tabular}{@{}p{0.23\linewidth}p{0.33\linewidth}p{0.38\linewidth}@{}}
\toprule
Starting point & Campaign & Result\\
\midrule
A question from the literature & Through chains of disks (\cref{sec:chains}), 81 agent tasks & $C_D=\Ustar$, from the published bounds 1.5932 and 1.5949\\
\addlinespace[2pt]
 & Directly on triangulations (\cref{sec:direct}), 246 agent tasks & $C_D=\Ustar$ without chains of disks, from the upper bound 2.42\\
\addlinespace[5pt]
Claims of an earlier campaign & Two campaigns in relay (\cref{sec:continuing}), 73 agent tasks in the later one & $C_D=\Ustar$\\
\addlinespace[2pt]
 & One campaign from a single claim (\cref{sec:continuing}), 137 agent tasks & $C_D=\Ustar$ without chains of disks\\
\addlinespace[5pt]
A question posed by \sysname & Eight short campaigns (\cref{sec:posing}), 17 or 18 agent tasks each & Three questions answered, and every answer passed two independent checks\\
\addlinespace[2pt]
 & One campaign (\cref{sec:capcert}) & CapCert, a complete study of dense retrieval\\
\bottomrule
\end{tabular}
\end{table}

\paragraph{The exact stretch factor of planar Delaunay triangulations} Starting from the published bounds 1.5932 and 1.5949, \textbf{one campaign of \sysname\ determined the worst-case stretch factor of planar Delaunay triangulations}. The campaign itself identified the number $\Ustar=1.5934986\ldots$ and proved that it is both an upper and a lower bound. The two bounds, which seven papers had narrowed since 1987, now coincide. The campaign comprised 81 agent tasks on a research tree with 26 claims. A further campaign was not allowed to reduce triangulations to chains of disks, the approach behind the best bounds since 2011. In 246 agent tasks on a tree with 80 claims, it lowered the upper bound on triangulations from 2.42 to $\Ustar$, and it showed that no finite point set attains $\Ustar$. \textbf{This campaign thus proved the same value directly on triangulations.} Neither campaign went straight to this number. Each first arrived at the candidate $1.5932512\ldots$, ruled it out by itself, and then computed $\Ustar$.

Both proofs are formalized in Lean~4, and their numerical steps are verified with interval arithmetic. The two proofs and the source code of \sysname\ are available at \repourl. We also gave the two questions to the language model alone, in its web interface and as a single agent, and none of the four answers determines the value (\cref{sec:baseline}). While this work was in progress, we learned that Yutong Ai had independently posted a proof of the same value, which goes through chains of disks and builds on our earlier paper~\cite{ai2026delaunay}. \Cref{rem:independent} in \cref{sec:direct} discusses how that proof relates to ours.

\paragraph{Campaigns that continue an earlier one} The exact value was also obtained by two campaigns in relay. The earlier campaign proved that the ratios of explicit chains of disks approach $\Ustar$ from below. The later campaign listed three claims of the earlier one among its accepted sources, and in 73 agent tasks it proved that $\Ustar$ is the exact value. A further campaign received only the claim that defines $\Ustar$, and it proved the same value directly on triangulations (\cref{sec:continuing}).

\paragraph{Research questions posed from a topic} We gave \sysname\ one paragraph on a topic, the use of Delaunay triangulations and their generalizations to analyse the representations of large models. \sysname\ posed ten research questions on this topic, gave each of them a first attempt, and scored each question together with the record of its attempt. Four questions were answered in the first attempt, and three questions met every threshold of the judges. For the eight theoretical questions, the first attempt was made twice, by a single agent and by a short campaign of \sysname. Three of these questions were answered. \textbf{On all three, the answer of the short campaign passed two independent checks, and the answer of the single agent did not.}

\paragraph{A complete study from a posed question} One of the posed questions grew into a complete study. A campaign on this question produced the study, which we call CapCert. The study concerns dense retrieval. A dense retrieval index stores one vector for each document and returns the documents whose vectors score highest against a query vector. The question is which sets of documents a given index can return at all, whatever the query vector. For a given query, CapCert \textbf{either finds a query vector that retrieves the whole answer set or certifies, in exact arithmetic, that no such vector exists}. At 64 bytes per document, a 32-dimensional half-precision index can return the whole answer set for only 23--26\% of the 1,670 multi-answer queries of the QUEST benchmark~\cite{malaviya2023quest}, depending on the encoder, whereas a 512-dimensional binary index can return it for all of them.

\subsection{Related work}
\label{sec:related}

Several recent systems keep the state of the research in a structure outside the agents. Danus stores verified facts, with their proofs and dependencies, in a shared graph~\cite{liu2026danus}. Arbor links hypotheses and evidence in a persistent tree~\cite{jin2026arbor}, and Cogentic records verified results in a persistent ledger~\cite{cai2026cogentic}. In these three systems a coordinating agent plans the work over the shared structure. Stellar Colosseum explores strategies for a proof before it decomposes the chosen proof into a graph of steps~\cite{lin2026stellar}, and SEEK-MATH keeps claims, ideas and proof attempts as separate objects~\cite{liu2026seekmath}. In these two systems a line of attack is recorded beside the verified results, as a strategy or as an idea. Where such systems fix a rule for leaving a line of attack, the rule reacts to failure: Arbor counts consecutive experiments without improvement, and the controller of SEEK-MATH acts after a set number of failed plans or rejected proofs.

In \sysname, a line of attack exists only as a route: a path of claims in the research tree, each proved and checked before the next one builds on it. Routes share their claims, so a proof can draw on several routes. The proof of \cref{sec:chains}, for example, uses six claims from four of the eight routes of its campaign. The decisions on routes follow fixed rules, which the engine enforces, and these rules do not wait for a failure. Every route is reviewed as a whole at every third claim, against a return to an earlier claim and against a new route at the root. All 26 reviews in the two campaigns of \cref{sec:campaign} found that their route had advanced, and seven of them left it nevertheless. Campaigns also connect: a campaign can start from the claims that an earlier campaign established or from a question that \sysname\ posed, so that a line of research can extend beyond any one campaign.

Other systems are built for breadth. Bolzano extracted about 3,800 open questions from research papers and answered about 200 of them~\cite{zamecnik2026bolzano}. LAIF reports 264 results in 44 fields on open questions that recent papers state~\cite{senge2026laif}, and an agent built on formal proof search resolved 9 of 353 open Erd\H{o}s problems~\cite{tsoukalas2026nexus}. \sysname\ is built for a different case, a single question whose answer needs many results that depend on one another. In the campaign of \cref{sec:direct}, the proof consists of eleven claims from seven of the 15 routes, and the campaign continued nearly four decades of papers.

Language models have also been used to propose research ideas and questions. The AI Scientist generates an idea and carries it through experiments to a manuscript~\cite{lu2024aiscientist,yamada2025aiscientistv2}, and LoopGT surveys the literature of game theory for open problems~\cite{zhao2026loopgt}. In a study with experts, the review scores of generated ideas fell once researchers had carried the ideas out~\cite{si2025gap}. \sysname\ therefore gives each selected question a first attempt, has further agents check the outcome, and assesses the question afterwards (\cref{sec:posing}). \Cref{app:related} discusses these systems and studies in more detail.

\paragraph{Organization} \Cref{sec:system} describes the research tree, the engine and the agents. \Cref{sec:campaign} reports the two campaigns that determined the exact stretch factor of planar Delaunay triangulations, together with the answers of the language model to the same questions without \sysname. \Cref{sec:verification} describes how the two proofs are verified, from the checks during a campaign to the formalization in Lean~4. \Cref{sec:beyond} goes beyond one campaign: it reports the campaigns that continued an earlier one, the questions that \sysname\ posed, and the study that grew from one of them. \Cref{sec:discussion} discusses the results, and \cref{sec:conclusion} concludes. The appendices give details of the engine (\cref{app:engine}), a longer discussion of related work (\cref{app:related}), the equations that define $\Ustar$ with details of the two campaigns (\cref{app:oneshot}), details of the campaigns of \cref{sec:continuing} (\cref{app:campaigns}), and details of the question loop (\cref{app:questions}).

\FloatBarrier
\section{The research tree and the engine}
\label{sec:system}

\begin{figure}[!ht]
\centering
\begin{tikzpicture}[figfont, x=1cm, y=1cm,
  note/.style={font=\sffamily\scriptsize},
  agent/.style={draw=solverblue!85!black, fill=white, rounded corners=2pt, line width=0.8pt, text width=2.45cm, minimum height=1.1cm, align=center, inner sep=3pt, font=\sffamily\scriptsize},
  frame/.style={draw=solverblue!70!black, fill=solverblue!4, rounded corners=3pt, line width=0.8pt},
  title/.style={font=\sffamily\footnotesize\bfseries, text=solverblue!85!black, anchor=north west}]
\draw[frame] (0,0.3) rectangle (6.6,5.45);
\node[title] at (0.12,5.36) {Research tree};
\node[draw=solverblue!85!black, fill=white, line width=0.9pt, minimum width=1.2cm, minimum height=0.6cm, inner sep=2pt, font=\sffamily\scriptsize] (root) at (0.88,3.20) {problem};
\node[claim] (n1) at (2.25,4.45) {};
\node[claim] (n2) at (3.15,4.45) {};
\node[claim] (n3) at (4.05,4.45) {};
\node[openclaim] (n4) at (4.95,4.45) {};
\node[claim] (m1) at (2.25,3.40) {};
\node[claim] (m2) at (3.15,3.40) {};
\node[claim, double, double distance=1.1pt] (m3) at (4.05,3.40) {};
\node[claim] (k1) at (3.15,2.35) {};
\node[claim] (k2) at (4.05,2.35) {};
\node[claim] (k3) at (4.95,2.35) {};
\node[closing, minimum size=5.2mm] (k4) at (5.85,2.35) {};
\node[claim] (p1) at (2.25,1.30) {};
\node[claim] (p2) at (3.15,1.30) {};
\node[openclaim] (p3) at (4.05,1.30) {};
\foreach \a/\b in {n1/n2, n2/n3, n3/n4, m1/m2, m2/m3, m1/k1, k1/k2, k2/k3, k3/k4, p1/p2, p2/p3}
  {\draw[treeedge] (\a) -- (\b);}
\foreach \a in {n1, m1, p1} {\draw[treeedge] (root.east) -- (\a);}
\draw[densely dashed, draw=black, line width=0.8pt, -{Stealth[length=2.0mm,width=1.6mm]}] (m3.north west) to[out=150,in=30] (m1.north east);
\node[note, anchor=west] at (4.36,3.40) {return};
\draw[densely dotted, draw=solverblue!70!black, line width=0.9pt, -{Stealth[length=1.9mm,width=1.5mm]}] (p2) -- (k3);
\node[note, anchor=west, align=left] at (4.42,1.42) {uses a claim of\\ another route};
\node[note, anchor=south] at (4.05,4.72) {review};
\node[note, anchor=south] at (4.95,4.72) {open};
\node[note, anchor=south] at (5.85,2.66) {closure};
\draw[decorate, decoration={brace, mirror, amplitude=3pt}, draw=black, line width=0.7pt] (2.02,0.98) -- (4.28,0.98);
\node[note, anchor=north] at (3.15,0.86) {a route};
\node[draw=black, fill=white, line width=0.7pt, rounded corners=1.5pt, align=left, inner sep=3.5pt, font=\sffamily\scriptsize, anchor=south west] (card) at (0.2,0.5)
  {\textbf{a node}\\ claim\\ proof\\ check report};
\draw[black, line width=0.6pt] (p1.west) -- (card.east |- p1.west);
\node[draw=black, fill=black!7, rounded corners=2pt, line width=0.8pt, minimum width=1.5cm, minimum height=3.3cm, align=center, inner sep=3pt, font=\sffamily\scriptsize] (engine) at (8.33,2.875)
  {{\footnotesize\bfseries Engine}\\[4pt] tests every\\ report\\ against\\ the rules\\[6pt] only writer\\ of the tree};
\draw[frame] (10.05,0.3) rectangle (16.25,5.45);
\node[title] at (10.17,5.36) {Agents: a new agent for every task};
\node[agent] (sel) at (11.6,3.95) {\textbf{Selector}\\ proposes the next claim};
\node[agent] (pro) at (14.7,3.95) {\textbf{Prover}\\ proves or refutes it};
\node[agent] (chk) at (14.7,1.65) {\textbf{Checker}\\ tries to refute\\ the proof};
\node[agent] (dec) at (11.6,1.65) {\textbf{Selector}\\ extends, returns\\ or ends the route};
\draw[flowarrow, draw=solverblue!85!black] (sel) -- (pro);
\draw[flowarrow, draw=solverblue!85!black] (pro) -- (chk);
\draw[flowarrow, draw=solverblue!85!black] (chk) -- (dec);
\draw[flowarrow, draw=solverblue!85!black] (dec) -- (sel);
\node[note, align=center] at (13.15,2.8) {the cycle\\ of a node};
\draw[flowarrow] (10.05,2.875) -- node[above, note] {reports} (engine.east);
\draw[flowarrow] (engine.west) -- node[above, note] {writes} (6.6,2.875);
\draw[flowarrow, rounded corners=4pt] (3.3,0.3) -- (3.3,-0.12) -- node[above, note] {agents read the tree} (13.15,-0.12) -- (13.15,0.3);
\end{tikzpicture}
\caption{The three components of a campaign: the research tree, the engine and the agents.}
\label{fig:system}
\end{figure}
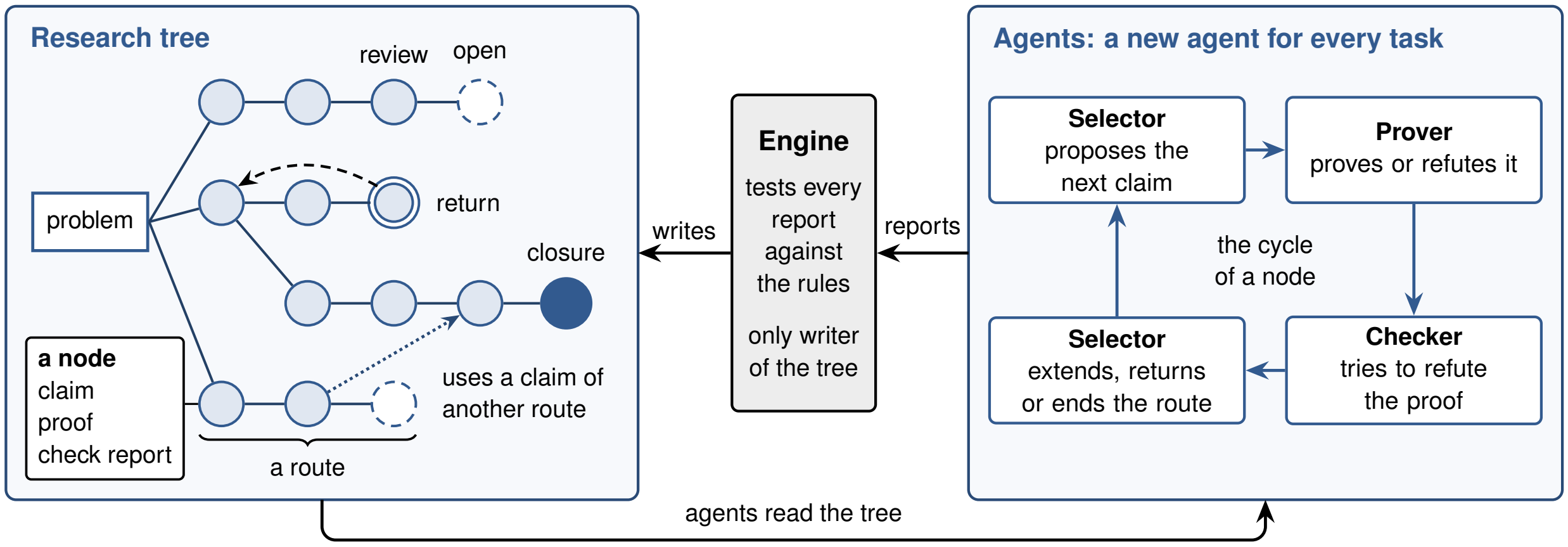

\sysname\ has two parts. The first part runs campaigns, and three components take part in a campaign: the research tree, the engine and the agents (\cref{fig:system}). \Cref{sec:tree,sec:engine,sec:agents} describe these components, and \cref{sec:starting} describes how a campaign starts. The rules that keep a long campaign directed at its question are presented in \cref{sec:rules}, together with their effect in two campaigns. The second part poses questions, and \cref{sec:posing} describes it.

\subsection{The research tree}
\label{sec:tree}

The research tree is the record of a campaign. The root of the tree holds the problem. A problem consists of the question, the condition under which the question counts as closed, and the sources that the campaign accepts as proved. We call the second part the \textbf{closure condition} and the third part the \textbf{accepted sources}. Every other node holds one claim, the proof or refutation that an agent wrote for it, and the report of its check. A claim can be proved, refuted or left unresolved. We call a claim \textbf{established} when it was proved and its proof passed the check.

The edges of the tree record which claim builds on which. A new node is attached below the node on whose claim it builds. Along a path through the tree, each claim therefore builds on the one before it, and such a path is a route. A route is the unit on which the rules of a campaign act: it is reviewed, continued or ended as a whole (\cref{sec:rules}). The brace in \cref{fig:system} marks one route. A claim may also use established claims of other routes, and its node records each such use. The dotted arrow in the figure marks one such use. An established claim is never edited.

\subsection{The engine}
\label{sec:engine}

The agents never write to the tree. An agent submits its report to the engine through a fixed set of tools that depends on its task, and the engine alone writes to the tree. The engine is an ordinary program and contains no language model. It tests each report against the rules of the campaign before it accepts the report. A report that breaks a rule goes back to its agent with a list of the violations, and an accepted proof or report becomes read-only. The engine enforces 299 rules of a campaign in this way, in its code or through the permissions of the agents (\cref{app:engine}). For example, the engine does not mark a claim as established unless a second agent has checked it. It also does not create a node or record a decision on a route unless the report of an agent recommends exactly this.

\subsection{The agents and the cycle of a node}
\label{sec:agents}

Every task goes to a new agent, and the agent ends when it has submitted its report. Three kinds of task form the cycle of a node (\cref{fig:system}, right). First, a selector reads the tree and proposes the next claim, together with the criteria by which the claim will count as proved or as refuted. Second, a prover writes down the task in exact terms and then submits a proof, a refutation, or a report of what blocked it. Third, a checker tries to refute the proof and then recommends whether to accept it. A proof that the checker does not accept goes to a new agent for repair (\cref{app:engine}). Once a node has passed its check, a new selector takes exactly one decision on its route: it extends the route by one node, returns to an earlier node and opens a different route there, or ends the route. A node is open until this decision has been recorded, and \cref{fig:system} draws open nodes with a dashed outline. Several routes go through this cycle at the same time.

One further agent, the root agent, schedules the work. It may also request a further route at the root of the tree when the open routes are few or too similar to one another, and a selector then chooses this route.

\subsection{Starting a campaign}
\label{sec:starting}

A campaign starts from a problem, and the user writes the problem (\cref{sec:tree}). The problem states the question, the closure condition and the accepted sources. Agents use an accepted source as it is stated, and they must prove any extension of it. The engine places the problem at the root of a new research tree and opens the first route.

A problem can come from three places. First, the question can come from the literature, and the accepted sources are then published results. The two campaigns of \cref{sec:campaign} started in this way. Second, the accepted sources can include established claims of an earlier campaign. The new campaign then continues the earlier one and does not repeat its work (\cref{sec:continuing}). Third, the question can be one that \sysname\ has posed. The user chooses such a question and approves its statement, and the question becomes the root of a new tree (\cref{sec:posing}).

\FloatBarrier
\section{One campaign: from the published bounds to the exact value}
\label{sec:campaign}

Starting from the published bounds, one campaign of \sysname\ determined the worst-case stretch factor of planar Delaunay triangulations, and a further campaign proved the same value without chains of disks. \Cref{sec:result} states the problem and the result. \Cref{sec:rules} presents the four rules that keep a long campaign on course, each with its effect in these two campaigns. \Cref{sec:chains,sec:direct} describe the two campaigns, and \cref{sec:baseline} reports the answers of the language model to the same two questions without \sysname.

\subsection{The problem and the result}
\label{sec:result}

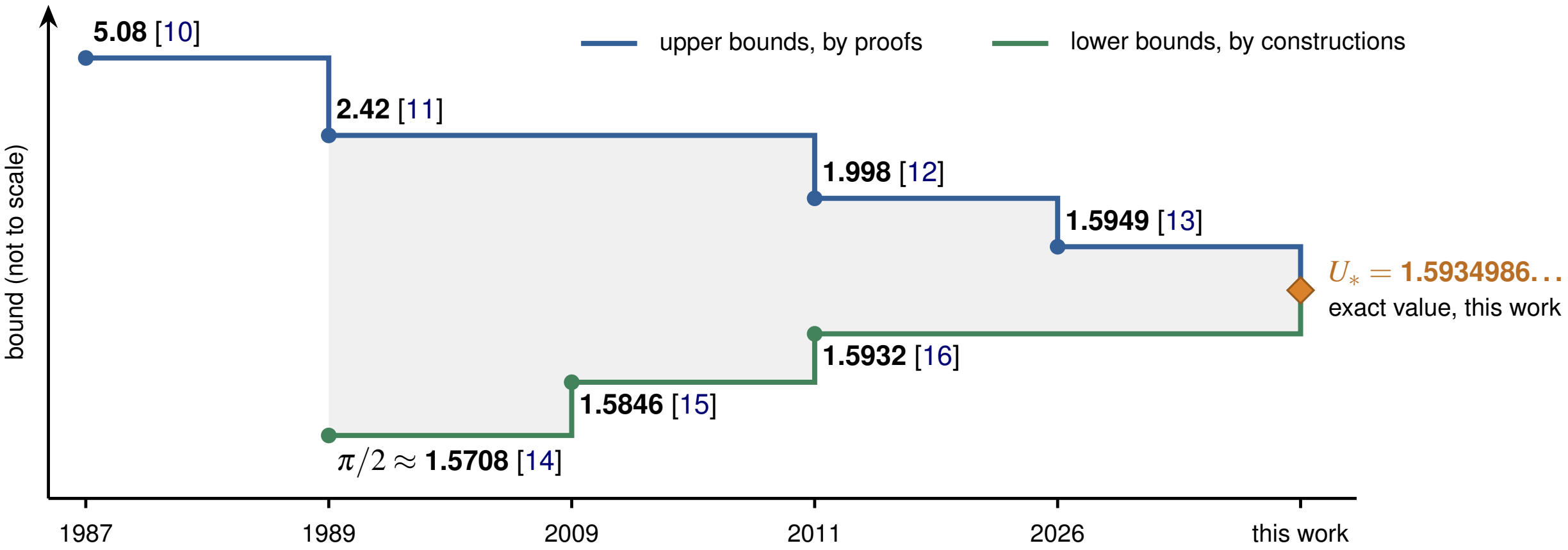
\begin{figure}[!ht]
\centering
\begin{tikzpicture}[figfont, x=0.965cm, y=1cm,
  note/.style={font=\sffamily\scriptsize},
  ub/.style={draw=solverblue!90!black, line width=1.5pt},
  lb/.style={draw=okgreen!85!black, line width=1.5pt},
  val/.style={font=\sffamily\footnotesize, inner sep=1.5pt}]
\fill[black!6] (3.2,3.6) -- (8.4,3.6) -- (8.4,2.95) -- (11.0,2.95) -- (11.0,2.45) -- (13.6,2.45) -- (13.6,1.55) -- (8.4,1.55) -- (8.4,1.05) -- (5.8,1.05) -- (5.8,0.5) -- (3.2,0.5) -- cycle;
\draw[ub] (0.6,4.4) -- (3.2,4.4) -- (3.2,3.6) -- (8.4,3.6) -- (8.4,2.95) -- (11.0,2.95) -- (11.0,2.45) -- (13.6,2.45) -- (13.6,2.0);
\foreach \x/\y in {0.6/4.4, 3.2/3.6, 8.4/2.95, 11.0/2.45} {\fill[solverblue!90!black] (\x,\y) circle (2.3pt);}
\node[val, anchor=south west] at (0.62,4.46) {\textbf{5.08}~\cite{dobkin1990}};
\node[val, anchor=south west] at (3.22,3.66) {\textbf{2.42}~\cite{keil1992}};
\node[val, anchor=south west] at (8.42,3.01) {\textbf{1.998}~\cite{xia2013}};
\node[val, anchor=south west] at (11.02,2.51) {\textbf{1.5949}~\cite{mo2026delaunay}};
\draw[lb] (3.2,0.5) -- (5.8,0.5) -- (5.8,1.05) -- (8.4,1.05) -- (8.4,1.55) -- (13.6,1.55) -- (13.6,2.0);
\foreach \x/\y in {3.2/0.5, 5.8/1.05, 8.4/1.55} {\fill[okgreen!85!black] (\x,\y) circle (2.3pt);}
\node[val, anchor=north west] at (3.22,0.44) {$\boldsymbol{\pi/2}\approx$ \textbf{1.5708}~\cite{chew1989}};
\node[val, anchor=north west] at (5.82,0.99) {\textbf{1.5846}~\cite{bose2011}};
\node[val, anchor=north west] at (8.42,1.49) {\textbf{1.5932}~\cite{xiazhang2011}};
\node[diamond, fill=hiorange, draw=hiorange!70!black, line width=0.6pt, inner sep=0pt, minimum size=8pt] at (13.6,2.0) {};
\node[anchor=west, align=left, font=\sffamily\footnotesize, inner sep=2pt] at (13.82,2.0) {\textbf{\color{hiorange!85!black}$\boldsymbol{\Ustar}=$ 1.5934986\ldots}\\[-1pt] {\scriptsize exact value, this work}};
\draw[draw=black, line width=0.9pt] (0.2,-0.15) -- (14.2,-0.15);
\foreach \x/\t in {0.6/1987, 3.2/1989, 5.8/2009, 8.4/2011, 11.0/2026} {\draw[black, line width=0.9pt] (\x,-0.15) -- (\x,-0.25); \node[note, anchor=north] at (\x,-0.28) {\t};}
\draw[black, line width=0.9pt] (13.6,-0.15) -- (13.6,-0.25); \node[note, anchor=north] at (13.6,-0.28) {this work};
\draw[draw=black, line width=0.9pt, -{Stealth[length=2.4mm,width=1.9mm]}] (0.2,-0.15) -- (0.2,4.95);
\node[note, rotate=90, anchor=south] at (0.12,2.4) {bound (not to scale)};
\draw[ub] (5.9,4.55) -- (6.5,4.55); \node[note, anchor=west] at (6.6,4.55) {upper bounds, by proofs};
\draw[lb] (10.3,4.55) -- (10.9,4.55); \node[note, anchor=west] at (11.0,4.55) {lower bounds, by constructions};
\end{tikzpicture}
\caption{The bounds on the worst-case stretch factor since 1987, and the exact value.}
\label{fig:bounds}
\end{figure}

Let $S$ be a finite set of points in the plane, and let $\mathcal{D}$ be a Delaunay triangulation of $S$. For two points $u,v\in S$, let $d_{\mathcal{D}}(u,v)$ be the length of the shortest path from $u$ to $v$ along the edges of $\mathcal{D}$. The stretch factor of $\mathcal{D}$ is the largest ratio $d_{\mathcal{D}}(u,v)/\lVert u-v\rVert$ over all pairs of distinct points of $S$. The worst-case stretch factor $C_D$ is the supremum of the stretch factors of all Delaunay triangulations of all finite point sets in the plane. \Cref{fig:bounds} shows the bounds on $C_D$ that were known before this work. Four proofs had lowered the upper bound since 1987, three constructions had raised the lower bound, and the best bounds were $1.5932\le C_D\le 1.5949$.

\begin{theorem}
\label{thm:main}
The worst-case stretch factor of planar Delaunay triangulations is $C_D=\Ustar$, where $\Ustar$ is the number defined by the system of equations~\eqref{eq:four} in \cref{app:oneshot}, and
\begin{equation}
1.593498601846181497 \;<\; \Ustar \;<\; 1.593498601846181498 .
\label{eq:ustar}
\end{equation}
The supremum has the same value when it is taken only over point sets in general position, that is, with no three points on a line and no four points on a circle.
\end{theorem}

Each of the two campaigns of this section proved that $C_D=\Ustar$, also for point sets in general position, and each found a proof of its own. We call them the \textbf{proof through chains} and the \textbf{direct proof}. The system that defines $\Ustar$ has four equations in four unknowns, and the campaign of \cref{sec:chains} derived it. It has exactly one solution in a small box, and $\Ustar$ is the first coordinate of this solution. The equations combine elementary functions, the solution $H$ of $\cos H=H$, and the solution of one ordinary differential equation (\cref{app:oneshot}). The complete proofs are available at \repourl.

The theorem has two halves. The upper bound says that in every Delaunay triangulation of every finite set of points, any two points $u$ and $v$ are joined by a path of length at most $\Ustar\lVert u-v\rVert$. This includes point sets with cocircular points, which have several Delaunay triangulations. The lower bound says that for every $\varepsilon>0$ there is a finite point set in general position whose Delaunay triangulation has a stretch factor greater than $\Ustar-\varepsilon$.

\paragraph{The two problems} Each campaign started from a problem with a question, a closure condition and accepted sources (\cref{sec:starting}). The question of both problems is the exact value of $C_D$. The closure condition asks for a real number that is given by explicit equations and enclosed between certified rational numbers, and for checked proofs of the two halves above for this number. The accepted sources are three papers: our earlier paper with the upper bound 1.5949~\cite{mo2026delaunay} and the two papers with the lower bounds 1.5846 and 1.5932~\cite{bose2011,xiazhang2011}. The problems give these bounds and no candidate for the exact value. Each problem also names two numbers that the engine tracks during the campaign, the best upper bound and the best lower bound on $C_D$ that an established claim has proved. We call them the \textbf{tracked bounds}.

The two problems differ in one requirement. The first problem admits every kind of proof. In particular, it admits the reduction of triangulations to chains of disks, through which the best upper bounds had been proved since 2011~\cite{xia2013,mo2026delaunay}. The second problem excludes this reduction: both bounds must be proved directly on triangulations and point sets. Its tracked upper bound therefore starts at 2.42, the bound of Keil and Gutwin~\cite{keil1992}. We call the two campaigns the \textbf{campaign through chains} and the \textbf{direct campaign}.

In both campaigns, network access was turned off for the agents. All agents used the language model GPT-6.3 Astra (\cref{app:oneshot}). \Cref{tab:campaigns} gives the two campaigns in numbers. An agent task is one task of a selector, a prover or a checker.

\begin{table}[t]
\centering
\caption{The two campaigns of this section in numbers.}
\label{tab:campaigns}
\small
\begin{tabular}{@{}lcc@{}}
\toprule
 & Campaign through chains & Direct campaign\\
\midrule
Claims in the research tree & 26 & 80\\
Routes & 8 & 15\\
Agent tasks & 81 & 246\\
\midrule
Reviews of routes & 5 & 21\\
\quad the route continued & 4 & 15\\
\quad return to the root & 1 & 3\\
\quad the route ended & 0 & 3\\
Routes requested by the root agent & 6 & 10\\
Claims that changed a tracked bound & 7 & 11\\
\midrule
Input tokens (millions) & 428.1 & 1,730.9\\
\quad of these, read from the cache & 412.7 & 1,675.6\\
Output tokens (millions) & 2.19 & 7.65\\
\bottomrule
\end{tabular}
\end{table}

\subsection{Keeping a long campaign on course}
\label{sec:rules}

A long campaign can go wrong in ways that no single task shows. It can collect results that lead nowhere, stay on a route that no longer pays, give up a route because the problem is hard, or stop at a partial result. Four rules of the engine guard against these four failures. We state each rule and then its effect in the two campaigns (\cref{tab:campaigns}).

\begin{figure}[t]
\centering
\begin{tikzpicture}[font=\sffamily\scriptsize,
  num/.style={font=\sffamily\scriptsize, inner sep=2.4pt},
  say/.style={font=\sffamily\scriptsize, align=center, inner sep=1.5pt},
  letter/.style={font=\sffamily\bfseries\normalsize, anchor=base west, inner sep=0pt},
  head/.style={font=\sffamily\footnotesize\bfseries, anchor=base west, inner sep=0pt},
  point/.style={draw=black, line width=0.65pt, -{Stealth[length=1.9mm,width=1.5mm]}}]
\pgfplotsset{
  bounds/.style={
    scale only axis, width=6.75cm, height=4.4cm, clip=false, ymin=1e-20, ymax=1e1,
    ytick={1e0,1e-3,1e-6,1e-9,1e-12,1e-15,1e-18}, yminorticks=false,
    axis lines=left, axis line style={black, line width=0.7pt, -}, tick style={black, line width=0.6pt}, tick align=outside,
    tick label style={font=\sffamily\scriptsize, /pgf/number format/assume math mode=true}, label style={font=\sffamily\scriptsize},
    ymajorgrids, grid style={black!18, line width=0.4pt}, xlabel={finished agent tasks}},
  upper/.style={solverblue!90!black, line width=1.5pt, const plot},
  lower/.style={okgreen!85!black, line width=1.5pt, const plot},
  upperdot/.style={only marks, mark=*, mark size=2.0pt, solverblue!90!black},
  lowerdot/.style={only marks, mark=square*, mark size=1.8pt, okgreen!85!black}}
\begin{semilogyaxis}[bounds, name=left, xmin=0, xmax=84, xtick={0,20,40,60,80}, ylabel={distance of the bound from $\Ustar$},
  yticklabels={1, 10\textsuperscript{\textminus3}, 10\textsuperscript{\textminus6}, 10\textsuperscript{\textminus9}, 10\textsuperscript{\textminus12}, 10\textsuperscript{\textminus15}, 10\textsuperscript{\textminus18}}]
\addplot[upper] coordinates {(0,1.361e-3) (33,1.014e-4) (47,3.792e-19) (81,3.792e-19)};
\addplot[lower] coordinates {(0,2.986e-4) (3,2.476e-4) (26,2.602e-6) (52,4.976e-16) (68,7.621e-18) (70,6.208e-19) (81,6.208e-19)};
\addplot[upperdot] coordinates {(0,1.361e-3) (33,1.014e-4) (47,3.792e-19)};
\addplot[lowerdot] coordinates {(0,2.986e-4) (3,2.476e-4) (26,2.602e-6) (52,4.976e-16) (68,7.621e-18) (70,6.208e-19)};
\node[num, anchor=south west] at (axis cs:33,1.014e-4) {9};
\node[num, anchor=north east] at (axis cs:47,3.792e-19) {14};
\node[num, anchor=north] at (axis cs:3,2.476e-4) {1};
\node[num, anchor=south west] at (axis cs:26,2.602e-6) {8};
\node[num, anchor=south west] at (axis cs:52,4.976e-16) {16};
\node[num, anchor=south west] at (axis cs:68,7.621e-18) {21};
\node[num, anchor=south west] at (axis cs:70,6.208e-19) {22};
\node[say, anchor=south west, text=solverblue!90!black] at (axis cs:1,3e-3) {upper bound};
\node[say, anchor=north west, text=okgreen!70!black] at (axis cs:5.6,9e-5) {lower bound};
\node[say] (c) at (axis cs:14,3e-11) {the first candidate\\ is ruled out};
\draw[point] (c.north) -- (axis cs:24.9,9e-7);
\end{semilogyaxis}
\node[letter] (la) at ($(left.north west)+(-0.95,0.30)$) {a};
\node[head] at ($(la.base east)+(0.16,0)$) {Campaign through chains};
\begin{semilogyaxis}[bounds, at={($(left.south east)+(0.95cm,0)$)}, anchor=south west, name=right, xmin=0, xmax=255, xtick={0,60,120,180,240}, yticklabels={}]
\addplot[upper] coordinates {(0,8.265e-1) (4,7.215e-2) (14,6.648e-2) (27,6.645e-2) (33,1.361e-3) (228,9.995e-13) (246,9.995e-13)};
\addplot[lower] coordinates {(0,2.986e-4) (6,2.482e-4) (22,2.478e-4) (23,2.474e-4) (44,2.474e-4) (95,2.164e-6) (116,1.000e-12) (246,1.000e-12)};
\addplot[solverblue!90!black, line width=1.5pt, dash pattern=on 3pt off 3pt] coordinates {(228,9.995e-13) (246,9.995e-13)};
\addplot[upperdot] coordinates {(0,8.265e-1) (4,7.215e-2) (14,6.648e-2) (27,6.645e-2) (33,1.361e-3) (228,9.995e-13)};
\addplot[lowerdot] coordinates {(0,2.986e-4) (6,2.482e-4) (22,2.478e-4) (23,2.474e-4) (44,2.474e-4) (95,2.164e-6) (116,1.000e-12)};
\node[num, anchor=north] at (axis cs:4,7.215e-2) {1};
\node[num, anchor=south] at (axis cs:15,6.648e-2) {4};
\node[num, anchor=south] at (axis cs:28,6.645e-2) {8};
\node[num, anchor=south west] at (axis cs:33,1.361e-3) {11};
\node[num, anchor=south west] at (axis cs:228,9.995e-13) {75};
\node[num, anchor=north] at (axis cs:6,2.482e-4) {2};
\node[num, anchor=north] at (axis cs:22.5,2.478e-4) {5, 7};
\node[num, anchor=north] at (axis cs:44,2.474e-4) {13};
\node[num, anchor=south west] at (axis cs:95,2.164e-6) {31};
\node[num, anchor=north] at (axis cs:116,1.000e-12) {35};
\node[say] (d) at (axis cs:50,3e-11) {the first candidate\\ is ruled out};
\draw[point] (d.north) -- (axis cs:91.8,9e-7);
\draw[draw=black, line width=0.65pt, {Stealth[length=1.9mm,width=1.5mm]}-{Stealth[length=1.9mm,width=1.5mm]}] (axis cs:116,1.2e-2) -- node[say, above] {five claims of the proof} (axis cs:228,1.2e-2);
\end{semilogyaxis}
\node[letter] (lb) at ($(right.north west)+(-0.35,0.30)$) {b};
\node[head] at ($(lb.base east)+(0.16,0)$) {Direct campaign};
\end{tikzpicture}
\caption{The tracked bounds of the two campaigns, as distances from $\Ustar$, against the finished agent tasks.}
\label{fig:progress}
\end{figure}
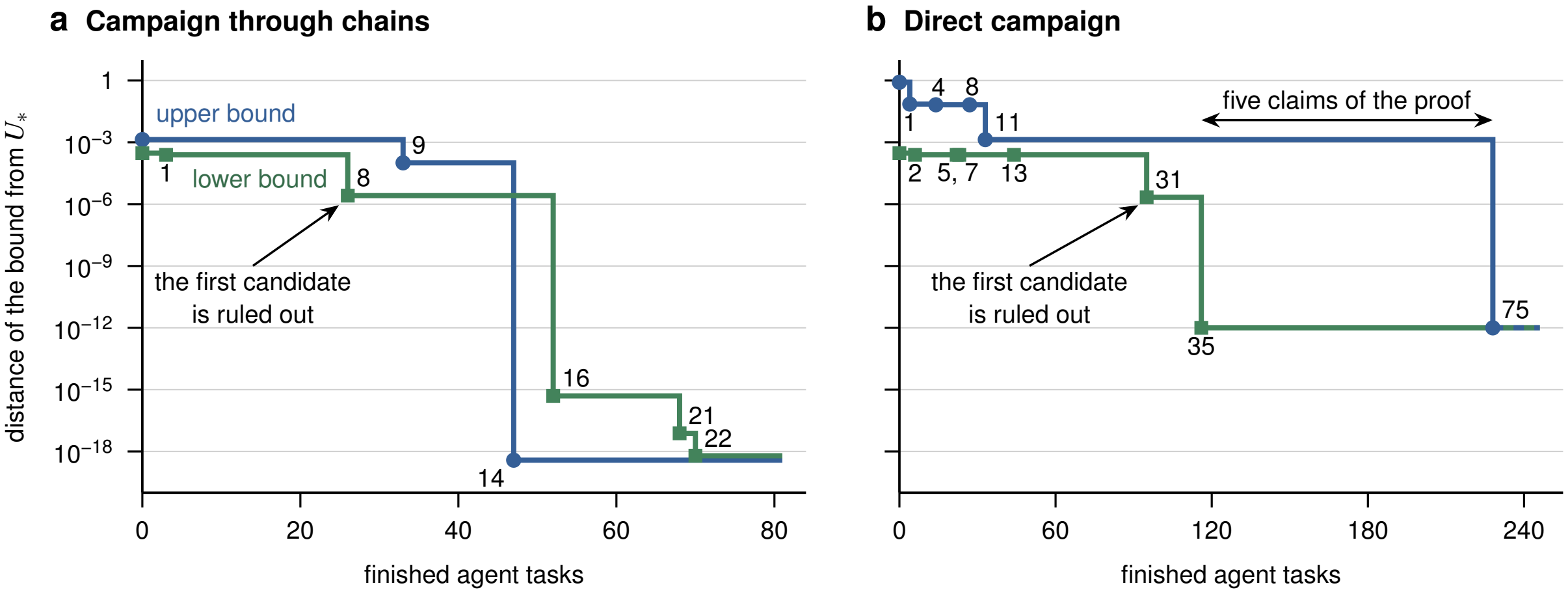

\paragraph{A claim comes with its use} A selector may propose a claim only together with its use. Its report must name the steps that would remain between the claim and the closure condition, and it must support the claim with evidence that can be checked, such as a preliminary derivation or a computation. In the two campaigns, most claims served the proof and not the tracked bounds: \textbf{only 7 of the 26 claims of the campaign through chains and 11 of the 80 claims of the direct campaign changed a tracked bound} (\cref{fig:progress}). Of the six claims that make up the proof through chains, one changed a tracked bound, and of the eleven claims of the direct proof, four did. In the direct campaign, the tracked upper bound stood at 1.5949 from claim 11 until claim 75 closed the question, and the five claims of the proof that prepared the upper bound in between changed no tracked bound. The evidence that the rule demands also had an effect. In both campaigns, the number $\Ustar$ first appeared in the report of a selector, as a computation in support of the claim that the selector proposed (\cref{sec:chains,sec:direct}).

\paragraph{Every route is reviewed at every third claim} The selector that decides on the route after such a claim reads the whole route, names the main obstacle that the route faced three claims earlier, and states what the established claims now say about this obstacle. It then compares three options: to continue the route, to return to an earlier node, and to start an independent route at the root. Routes were reviewed 5 times in the campaign through chains and 21 times in the direct campaign. Of these 26 reviews, 19 continued the route, four returned to the root and opened a different route there, and three ended the route. Every review found that its route had advanced, so the seven reviews that left their route did not react to a failure. Four of them judged that a different route would bring the campaign closer to closure, and three found that other claims already covered what their route could still contribute. \textbf{Two of these four returns changed the course of their campaigns.}

In the campaign through chains, the route of claims 2, 5 and 9 had just lowered the upper bound from 1.5949 to 1.5936. Its review judged that a further step of this kind would gain little. It found that the most useful next result was a lower bound at the value that another route was about to prove as an upper bound. The selector returned to the root and opened a route for this lower bound, and the second claim of the new route closed the question.

In the direct campaign, the route of claims 11, 17 and 24 was proving that a first candidate, the number $1.5932512\ldots$, is an upper bound, which would have made it the exact value. Its review looked for the comparison that this proof still lacked, and it found a triangulation with a ratio near 1.5934964 instead. The selector returned to the root and proposed this triangulation as a claim. The claim was proved, and it ruled the candidate out.

\paragraph{A route ends only on stated grounds} There are three such grounds: the claim of the route was refuted, another node already establishes what the route could still contribute, or no supported continuation remains. The difficulty of the problem and repeated failures are not accepted as grounds. In the two campaigns, no route was given up. In the direct campaign five routes ended, all on the second ground: claims 62 and 65, which lie on two other routes, already established what these five routes could still contribute. The claims of an ended route stay in the tree, and the direct proof contains five claims of two of these routes.

\paragraph{The closure condition is fixed} The closure condition is part of the problem, and no agent can change it. A campaign does not end when a route ends or when a partial result is established. It runs until an established claim meets the closure condition. Both campaigns passed results that could have been reported by themselves. The campaign through chains had narrowed the bounds to $1.593496\le C_D\le 1.5936$, and the direct campaign had proved the bound 1.5949 without chains of disks. Neither campaign stopped there. The root agent serves the same purpose when it requests a further route (\cref{sec:agents}). It did so 6 times in the campaign through chains and 10 times in the direct campaign, each time with a reason. Its last request in the direct campaign reads: \emph{``The upper investigations have repeatedly produced conditional tests and size estimates, without a new evaluated rational bound since [claim 11] or a matching upper value. The present frontier is too repetitive in that respect.''} \textbf{The route opened on this request began with claim 65, and its second claim, claim 75, closed the question.}

\subsection{The campaign through chains of disks}
\label{sec:chains}

\begin{figure}[t]
\centering
\input{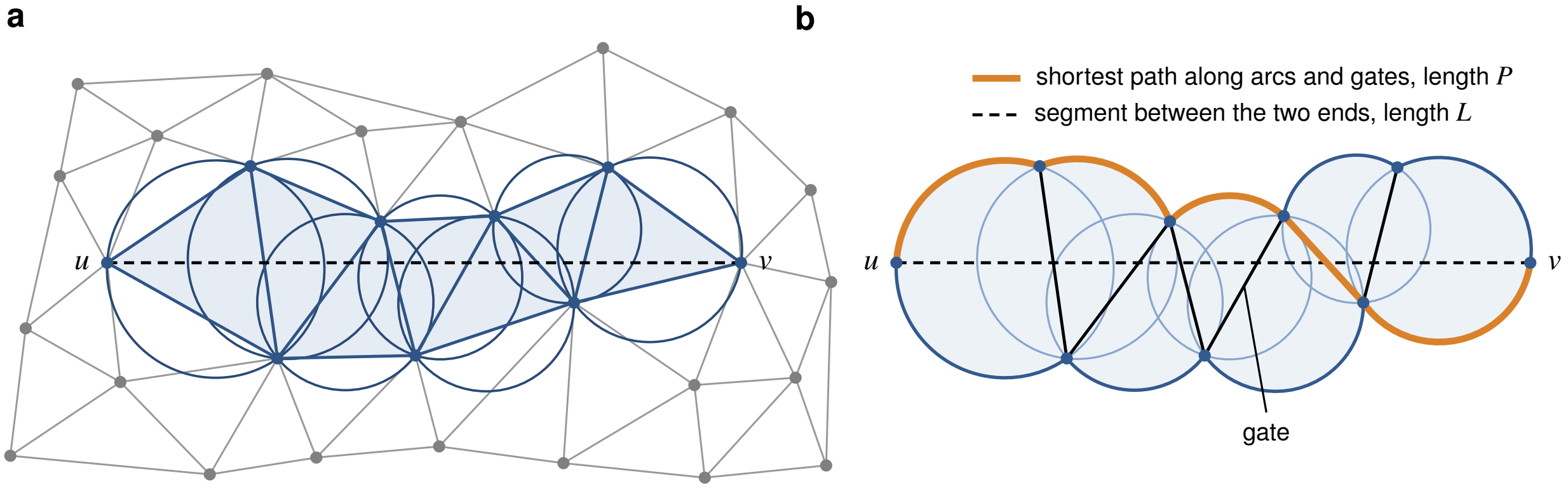}
\caption{From a Delaunay triangulation (\textbf{a}) to a chain of disks (\textbf{b}).}
\label{fig:chain}
\end{figure}

\paragraph{Chains of disks} Consider two points $u$ and $v$ of a Delaunay triangulation and the triangles that the segment from $u$ to $v$ crosses (\cref{fig:chain}a). The circumdisks of these triangles form a sequence in which consecutive disks overlap. A \textbf{chain of disks} is such a sequence of disks, considered without the triangulation (\cref{fig:chain}b), and the common chord of two consecutive disks is called a \textbf{gate}. The ratio of a chain is $P/L$, where $P$ is the length of the shortest path between its two ends along the arcs and gates, and $L$ is the distance between the two ends. A number that bounds the ratios of all chains also bounds $C_D$~\cite{mo2026delaunay}, and the best upper bounds had been proved in this way~\cite{xia2013,mo2026delaunay}. In the other direction, a chain with a large ratio gives a lower bound on $C_D$ only when a point set realizes it.

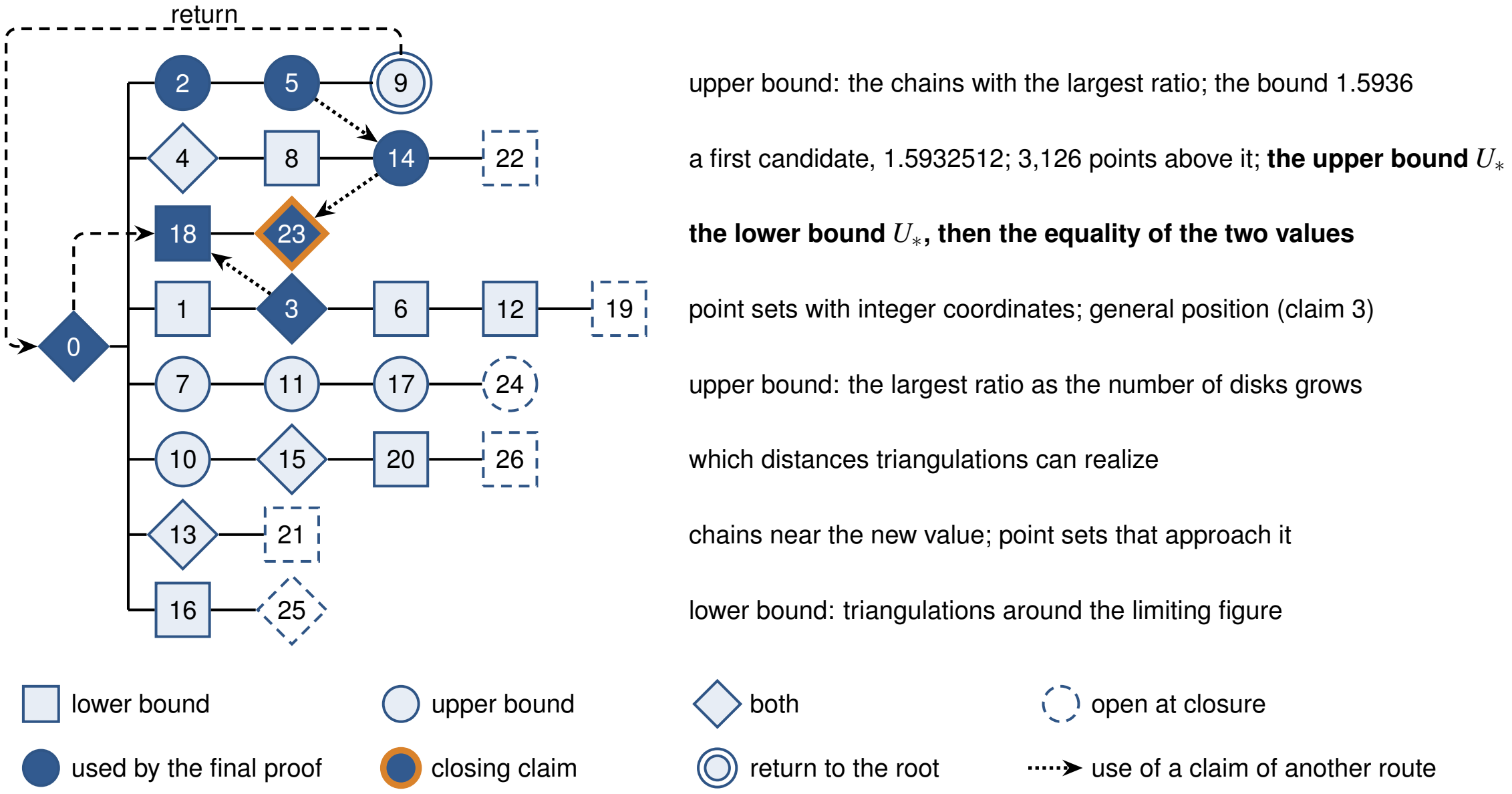
\begin{figure}[t]
\centering
\begin{tikzpicture}[font=\sffamily\scriptsize, x=1.08cm, y=0.745cm,
  tfin/.style={tcl, draw=hiorange, line width=1.8pt},
  tuse/.style={draw=black, densely dotted, line width=1.0pt, -{Stealth[length=2.0mm,width=1.6mm]}},
  tret/.style={draw=black, densely dashed, line width=0.8pt, rounded corners=3pt, -{Stealth[length=2.0mm,width=1.6mm]}},
  tline/.style={tlab, text height=1.35ex, text depth=0.35ex}]
\node[tsh, tcl] (n0) at (0,-3.5) {0};
\node[tup, tcl] (n2) at (1,0) {2};
\node[tup, tcl] (n5) at (2,0) {5};
\node[tup, trt] (n9) at (3,0) {9};
\node[tsh] (n4) at (1,-1) {4};
\node[tlo] (n8) at (2,-1) {8};
\node[tup, tcl] (n14) at (3,-1) {14};
\node[tlo, top] (n22) at (4,-1) {22};
\node[tlo, tcl] (n18) at (1,-2) {18};
\node[tsh, tfin] (n23) at (2,-2) {23};
\node[tlo] (n1) at (1,-3) {1};
\node[tsh, tcl] (n3) at (2,-3) {3};
\node[tlo] (n6) at (3,-3) {6};
\node[tlo] (n12) at (4,-3) {12};
\node[tlo, top] (n19) at (5,-3) {19};
\node[tup] (n7) at (1,-4) {7};
\node[tup] (n11) at (2,-4) {11};
\node[tup] (n17) at (3,-4) {17};
\node[tup, top] (n24) at (4,-4) {24};
\node[tup] (n10) at (1,-5) {10};
\node[tsh] (n15) at (2,-5) {15};
\node[tlo] (n20) at (3,-5) {20};
\node[tlo, top] (n26) at (4,-5) {26};
\node[tsh] (n13) at (1,-6) {13};
\node[tlo, top] (n21) at (2,-6) {21};
\node[tlo] (n16) at (1,-7) {16};
\node[tsh, top] (n25) at (2,-7) {25};
\draw[ttr] (n0.east) -- (0.5,-3.5) (0.5,0) -- (0.5,-7);
\foreach \b in {n2, n4, n1, n7, n10, n13, n16} {\draw[ttr] (0.5,0 |- \b.west) -- (\b.west);}
\foreach \a/\b in {n2/n5, n5/n9, n4/n8, n8/n14, n14/n22, n18/n23, n1/n3, n3/n6, n6/n12, n12/n19,
                   n7/n11, n11/n17, n17/n24, n10/n15, n15/n20, n20/n26, n13/n21, n16/n25}
  {\draw[ttr] (\a) -- (\b);}
\draw[tuse] (n5) -- (n14);
\draw[tuse] (n14) -- (n23);
\draw[tuse] (n3) -- (n18);
\draw[tret] (n9.north) -- (3,0.72) -- (-0.62,0.72) -- (-0.62,-3.5) -- (n0.west);
\draw[tret] (n0.north) -- (0,-2) -- (n18.west);
\node[anchor=south, inner sep=1.5pt] at (1.2,0.72) {return};
\node[tline] at (5.6,0)  {upper bound: the chains with the largest ratio; the bound 1.5936};
\node[tline] at (5.6,-1) {a first candidate, 1.5932512; 3,126 points above it; \textbf{the upper bound $U_{*}$}};
\node[tline] at (5.6,-2) {\textbf{the lower bound $U_{*}$, then the equality of the two values}};
\node[tline] at (5.6,-3) {point sets with integer coordinates; general position (claim 3)};
\node[tline] at (5.6,-4) {upper bound: the largest ratio as the number of disks grows};
\node[tline] at (5.6,-5) {which distances triangulations can realize};
\node[tline] at (5.6,-6) {chains near the new value; point sets that approach it};
\node[tline] at (5.6,-7) {lower bound: triangulations around the limiting figure};
\begin{scope}[shift={(-0.3,-8.25)}]
\node[tlo, minimum size=3.5mm] at (0,0) {}; \node[tline] at (0.24,0) {lower bound};
\node[tup, minimum size=3.5mm] at (3.3,0) {}; \node[tline] at (3.54,0) {upper bound};
\node[tsh, minimum size=4.7mm] at (6.2,0) {}; \node[tline] at (6.46,0) {both};
\node[tup, top, minimum size=3.5mm] at (9.35,0) {}; \node[tline] at (9.59,0) {open at closure};
\node[tup, tcl, minimum size=3.5mm] at (0,-0.85) {}; \node[tline] at (0.24,-0.85) {used by the final proof};
\node[tup, tfin, minimum size=3.5mm] at (3.3,-0.85) {}; \node[tline] at (3.54,-0.85) {closing claim};
\node[tup, trt, minimum size=3.1mm] at (6.2,-0.85) {}; \node[tline] at (6.46,-0.85) {return to the root};
\draw[tuse] (9.05,-0.85) -- (9.55,-0.85); \node[tline] at (9.59,-0.85) {use of a claim of another route};
\end{scope}
\end{tikzpicture}
\caption{The research tree of the campaign through chains.}
\label{fig:tree}
\end{figure}

\paragraph{The research tree} The campaign built a tree of 26 claims on eight routes (\cref{fig:tree}). The claims are numbered in the order of their creation. Each row of the figure is one route, and the text on the right says what the route studied. The dark nodes hold the six claims of the proof, which lie on four of the eight routes.

\paragraph{How the value was found} The campaign began with explicit point sets. Claim 1 verified a set of 7,042 points with integer coordinates whose Delaunay triangulation has a stretch factor above 1.593251. The value itself was found on the route of claims 4, 8 and 14. At every gate of a chain, one end is farther from $u$ than the other, measured along the chain. We say that a chain has a \textbf{switch} where this farther end changes from one side of the chain to the other. Claim 4 determined the largest ratio in a family of symmetric chains without switches, a number between 1.59325124 and 1.59325126. This number was the first candidate for $C_D$. The selector that then decided on the route tested the inequality behind claim 4 at a switch, and the inequality failed there by a small amount. The selector therefore admitted switches. With one switch in each half of the chain, its numerical optimization reached the ratio 1.5934897, and with switches repeated without end it reached 1.5934986. It wrote down four equations for this limit and solved them numerically. \textbf{These are the equations that define $\Ustar$ in \cref{thm:main}.} As evidence for its next claim, the selector designed a set of 3,126 points with integer coordinates that realizes a chain with two switches in each half. Claim 8 proved that this set is in general position and that its Delaunay triangulation has a stretch factor above 1.593496. This ruled out the first candidate.

\paragraph{The upper bound} Three claims on two routes prove the upper bound. Claim 2 proves that among the chains with at most $n$ disks, one chain attains the largest ratio. Claim 5 proves that in such a chain every gate lies on a shortest path between the two ends of the chain. It then shows that the bound $P\le UL$ holds for all chains whenever two functions of three angles satisfy four comparisons, each about one disk or one gate. Claim 14 proves that the four equations have exactly one solution in their box, builds two such functions at $U=\Ustar$ from this solution, and proves the four comparisons, where a program verifies the remaining inequalities with interval arithmetic. Hence no chain of disks has a ratio above $\Ustar$, and therefore $C_D\le\Ustar$.

\paragraph{The lower bound and the closing claim} The lower bound came from the route that the review of \cref{sec:rules} opened. Its first claim, claim 18, considers arms: an arm is one half of a symmetric chain whose disks shrink towards a tip and which has infinitely many switches. The claim proves that the ratio is largest for exactly one arm, the arm that repeats one and the same switch for ever. It then builds Delaunay triangulations whose stretch factors approach this maximum: the gates of the arm and of its mirror image become edges, and fine square grids fill the region outside, turned so that no path through them is shorter. By claim 3, every Delaunay triangulation of a finite point set can be imitated by a point set in general position with integer coordinates, so the lower bound also holds in general position. Claim 23 then proves that the maximum of claim 18 is the number $\Ustar$ of claim 14: the curves behind the two descriptions solve the same differential equation with the same initial value. This claim met the closure condition, and the engine closed the question.

\paragraph{Chains lose nothing} Claim 14 bounds the ratio of every chain of disks by $\Ustar$, and Delaunay triangulations approach $\Ustar$. \textbf{The passage from triangulations to chains of disks therefore loses nothing.} This answers the main open question of our earlier paper, which reads~\cite[Section~8]{mo2026delaunay}: \emph{``The main open question is the disk-chain gap: whether the passage from triangulations to the larger class of disk chains loses anything.''}

\FloatBarrier
\subsection{The campaign directly on triangulations}
\label{sec:direct}

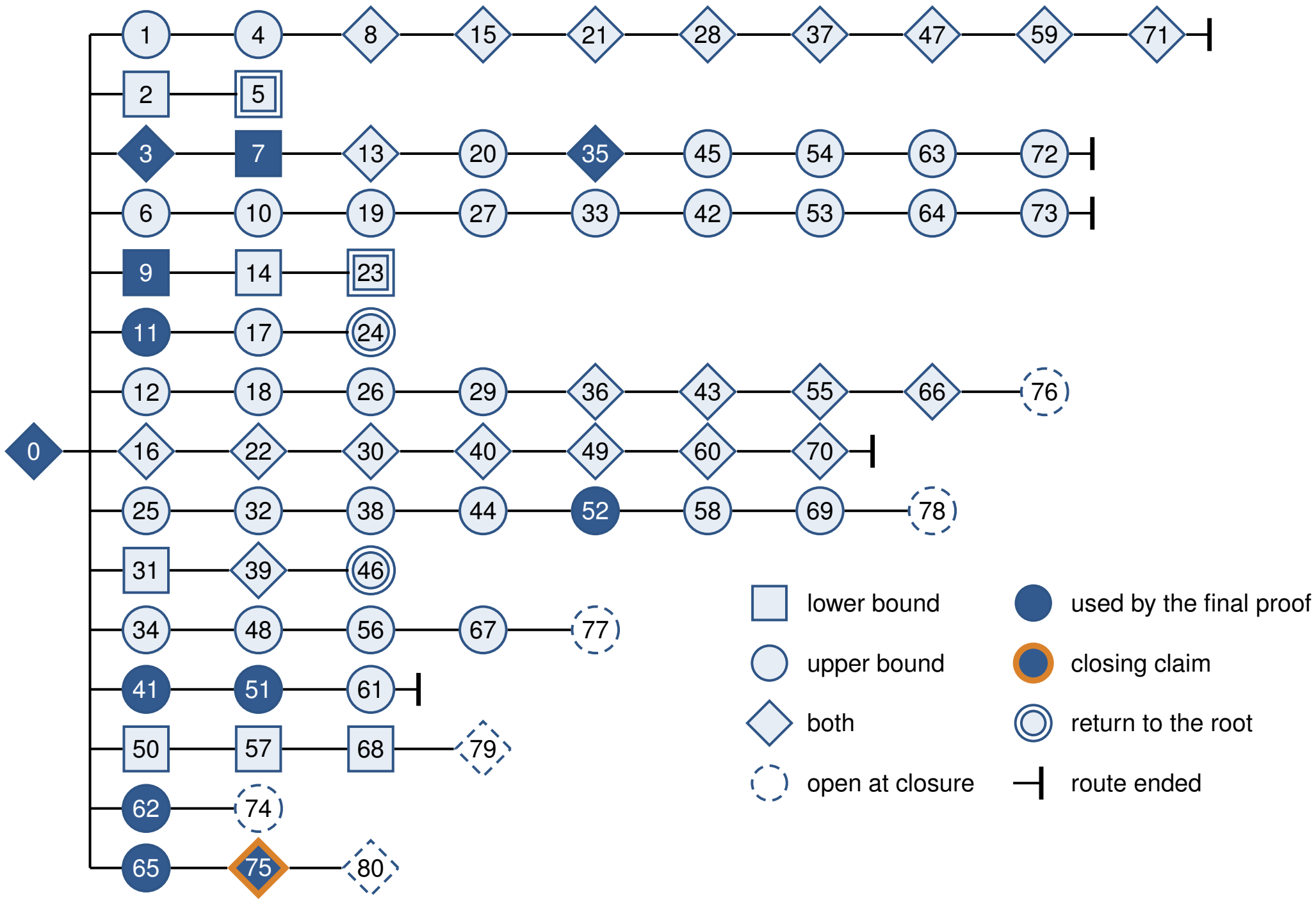
\begin{figure}[t]
\centering
\begin{tikzpicture}[font=\sffamily\scriptsize, x=1.16cm, y=0.615cm,
  loN/.style={tlo, minimum size=4.6mm}, loU/.style={loN, tcl}, loO/.style={loN, top}, loR/.style={loN, minimum size=4.1mm, trt, double distance=1.0pt},
  upN/.style={tup, minimum size=4.8mm}, upU/.style={upN, tcl}, upO/.style={upN, top}, upR/.style={upN, minimum size=4.3mm, trt, double distance=1.0pt},
  biN/.style={tsh, minimum size=5.8mm}, biU/.style={biN, tcl}, biO/.style={biN, top}, biC/.style={biU, draw=hiorange, line width=1.8pt},
  tline/.style={tlab, text height=1.35ex, text depth=0.35ex}]
\node[biU] (m0) at (0,-7) {0};
\foreach \n/\x/\s in {1/1/upN, 4/2/upN, 8/3/biN, 15/4/biN, 21/5/biN, 28/6/biN, 37/7/biN, 47/8/biN, 59/9/biN, 71/10/biN} {\node[\s] (m\n) at (\x,-0) {\n};}
\foreach \n/\x/\s in {2/1/loN, 5/2/loR} {\node[\s] (m\n) at (\x,-1) {\n};}
\foreach \n/\x/\s in {3/1/biU, 7/2/loU, 13/3/biN, 20/4/upN, 35/5/biU, 45/6/upN, 54/7/upN, 63/8/upN, 72/9/upN} {\node[\s] (m\n) at (\x,-2) {\n};}
\foreach \n/\x/\s in {6/1/upN, 10/2/upN, 19/3/upN, 27/4/upN, 33/5/upN, 42/6/upN, 53/7/upN, 64/8/upN, 73/9/upN} {\node[\s] (m\n) at (\x,-3) {\n};}
\foreach \n/\x/\s in {9/1/loU, 14/2/loN, 23/3/loR} {\node[\s] (m\n) at (\x,-4) {\n};}
\foreach \n/\x/\s in {11/1/upU, 17/2/upN, 24/3/upR} {\node[\s] (m\n) at (\x,-5) {\n};}
\foreach \n/\x/\s in {12/1/upN, 18/2/upN, 26/3/upN, 29/4/upN, 36/5/biN, 43/6/biN, 55/7/biN, 66/8/biN, 76/9/upO} {\node[\s] (m\n) at (\x,-6) {\n};}
\foreach \n/\x/\s in {16/1/biN, 22/2/biN, 30/3/biN, 40/4/biN, 49/5/biN, 60/6/biN, 70/7/biN} {\node[\s] (m\n) at (\x,-7) {\n};}
\foreach \n/\x/\s in {25/1/upN, 32/2/upN, 38/3/upN, 44/4/upN, 52/5/upU, 58/6/upN, 69/7/upN, 78/8/upO} {\node[\s] (m\n) at (\x,-8) {\n};}
\foreach \n/\x/\s in {31/1/loN, 39/2/biN, 46/3/upR} {\node[\s] (m\n) at (\x,-9) {\n};}
\foreach \n/\x/\s in {34/1/upN, 48/2/upN, 56/3/upN, 67/4/upN, 77/5/upO} {\node[\s] (m\n) at (\x,-10) {\n};}
\foreach \n/\x/\s in {41/1/upU, 51/2/upU, 61/3/upN} {\node[\s] (m\n) at (\x,-11) {\n};}
\foreach \n/\x/\s in {50/1/loN, 57/2/loN, 68/3/loN, 79/4/biO} {\node[\s] (m\n) at (\x,-12) {\n};}
\foreach \n/\x/\s in {62/1/upU, 74/2/upO} {\node[\s] (m\n) at (\x,-13) {\n};}
\foreach \n/\x/\s in {65/1/upU, 75/2/biC, 80/3/biO} {\node[\s] (m\n) at (\x,-14) {\n};}
\draw[ttr] (m0.east) -- (0.5,-7) (0.5,0) -- (0.5,-14);
\foreach \b in {m1, m2, m3, m6, m9, m11, m12, m16, m25, m31, m34, m41, m50, m62, m65} {\draw[ttr] (0.5,0 |- \b.west) -- (\b.west);}
\foreach \a/\b in {m1/m4, m4/m8, m8/m15, m15/m21, m21/m28, m28/m37, m37/m47, m47/m59, m59/m71, m2/m5, m3/m7,
                   m7/m13, m13/m20, m20/m35, m35/m45, m45/m54, m54/m63, m63/m72, m6/m10, m10/m19, m19/m27,
                   m27/m33, m33/m42, m42/m53, m53/m64, m64/m73, m9/m14, m14/m23, m11/m17, m17/m24, m12/m18,
                   m18/m26, m26/m29, m29/m36, m36/m43, m43/m55, m55/m66, m66/m76, m16/m22, m22/m30, m30/m40,
                   m40/m49, m49/m60, m60/m70, m25/m32, m32/m38, m38/m44, m44/m52, m52/m58, m58/m69, m69/m78,
                   m31/m39, m39/m46, m34/m48, m48/m56, m56/m67, m67/m77, m41/m51, m51/m61, m50/m57, m57/m68,
                   m68/m79, m62/m74, m65/m75, m75/m80}
  {\draw[ttr] (\a) -- (\b);}
\foreach \a in {m61, m70, m71, m72, m73} {\draw[ttr] (\a.east) -- ++(2.4mm,0) coordinate (e); \draw[ttr, line width=1.3pt] ($(e)+(0,-1.7mm)$) -- ($(e)+(0,1.7mm)$);}
\begin{scope}[shift={(6.55,-9.55)}, y=0.62cm]
\node[loN, minimum size=3.5mm] at (0,0) {}; \node[tline] at (0.3,0) {lower bound};
\node[upN, minimum size=3.6mm] at (0,-1) {}; \node[tline] at (0.3,-1) {upper bound};
\node[biN, minimum size=4.7mm] at (0,-2) {}; \node[tline] at (0.3,-2) {both};
\node[upO, minimum size=3.6mm] at (0,-3) {}; \node[tline] at (0.3,-3) {open at closure};
\node[upU, minimum size=3.6mm] at (2.35,0) {}; \node[tline] at (2.65,0) {used by the final proof};
\node[upU, draw=hiorange, line width=1.8pt, minimum size=3.6mm] at (2.35,-1) {}; \node[tline] at (2.65,-1) {closing claim};
\node[upR, minimum size=3.1mm] at (2.35,-2) {}; \node[tline] at (2.65,-2) {return to the root};
\draw[ttr] (2.17,-3) -- (2.42,-3); \draw[ttr, line width=1.3pt] ($(2.42,-3)+(0,-1.7mm)$) -- ($(2.42,-3)+(0,1.7mm)$); \node[tline] at (2.65,-3) {route ended};
\end{scope}
\end{tikzpicture}
\caption{The research tree of the direct campaign.}
\label{fig:tree-direct}
\end{figure}

\paragraph{The research tree} The direct campaign had to prove both bounds without chains of disks (\cref{sec:result}). It built a tree of 80 claims on 15 routes (\cref{fig:tree-direct}). The dark nodes hold the eleven claims of the proof, which lie on seven of the 15 routes.

\paragraph{From 2.42 to 1.5949} The upper bound moved first. Claim 1 proved the bound 1.6657, claims 4 and 8 lowered it to 1.6600, and claim 11 reached 1.5949, the best bound that had been proved through chains. All of these bounds hold for every Delaunay triangulation, and none of their proofs uses a chain of disks.

\paragraph{The first candidate} The lower bound led to the same first candidate as in the campaign through chains. Claim 9 determined the best ratio in a class of symmetric configurations, the number $1.5932512488\ldots$, and claim 13 proved that point sets in general position approach it. A route then set out to prove that this number is also an upper bound. As \cref{sec:rules} reports, the review of this route found a triangulation with a larger ratio. Claim 31 verified it and proved the lower bound 1.5934964.

\paragraph{The value} In the triangulation of claim 31, the end of a crossed edge that is farther from $u$ changes sides four times. The selector that next decided on the route of claim 13 let it change sides without limit. It wrote down a differential equation and three further equations for the limit, and it computed $1.593498601846181$. Claim 35 proved that these equations have exactly one solution in their box, and that the stretch factors of point sets in general position approach the number that they define. \textbf{The two campaigns arrived at the same equations in different variables}: a change of variables turns the equations of the direct campaign into the system~\eqref{eq:four} (\cref{app:oneshot}).

\paragraph{The upper bound} With claim 35 the lower bound had reached $\Ustar$, and the upper bound stood at 1.5949. The campaign needed forty more claims for the upper bound. Its proof follows the segment from $u$ to $v$ through the triangles that the segment crosses. Every point of the set receives a label, its distance from $u$ in the triangulation, and the labels of the two ends of an edge differ by at most the length of the edge. Of each crossed triangle, the proof keeps the circumcircle, the two edges through which the segment enters and leaves, and the labels of their ends. The segment thus passes through steps of two kinds: inside a triangle the circle stays and the crossed edge changes, and between two triangles the edge stays and the circle changes. Call the gain of a step the growth of the label minus $\Ustar$ times the progress along the segment, and let $\Gamma$ be the largest gain that any continuation by such steps can still collect. By its definition, $\Gamma$ satisfies one inequality for each crossed triangle and one for each edge between two consecutive triangles, and the sum of these inequalities from $u$ to $v$ is $d_{\mathcal{D}}(u,v)\le\Ustar\lVert u-v\rVert$. The labels are distances in the triangulation itself, and \textbf{the triangulation is never reduced to a chain of disks.}

The work lies in proving that $\Gamma$ is finite, that is, that no sequence of such steps gains without limit. Starting from the bound of claim 11, claims 52 and 65 prove that it suffices to consider the sequences in which, at every change of the circle, the labels of the two ends of the edge differ by the full length of the edge: if any sequence violated the bound, a sequence of this form would. For these sequences, an explicit function pays for every step. Claims 41 and 51 constructed this function where the arc of the circle in front of the edge is short or long, and claim 62 constructed it in between, where a program verifies the remaining inequalities with interval arithmetic. Claim 75 assembled the proof from these claims and from claim 35, and it closed the question.

\paragraph{The lower bound} For the lower bound, claim 35 builds strips of triangles from the pieces of claim 9. In such a strip the farther end changes sides again and again, and after $k$ changes the ratio of the strip is within about $0.045^k$ of $\Ustar$. Further triangles outside the strip complete it to a Delaunay triangulation without shortening any distance inside the strip (claim 7), and a small displacement of the points gives general position (claim 3).

\paragraph{No finite point set attains the value} Two further claims of the direct campaign, outside its proof, show how close a set of $N$ points can come to $\Ustar$.

\begin{proposition}
\label{prop:finite}
Every Delaunay triangulation of $N$ points has a stretch factor of at most $\Ustar-10^{-850}/N^2$. For every sufficiently large $N$, there is a set of at most $N$ points in general position whose Delaunay triangulation has a stretch factor above $\Ustar-2^{292}/N^2$. In particular, no finite point set attains $\Ustar$.
\end{proposition}

Claim 78 proves the first bound, and claim 68 proves the second. Thus the supremum of the stretch factor over all sets of $N$ points differs from $\Ustar$ by an amount of order $1/N^2$.

\begin{remark}[An independent proof]
\label{rem:independent}
While this work was in progress, we learned that Yutong Ai had independently posted a proof of the exact value of the stretch factor of Delaunay triangulations~\cite{ai2026delaunay}. Building on the progress accounting framework of our earlier paper~\cite{mo2026delaunay}, that proof shows that it suffices to bound the chains of disks in which every gate lies on a shortest path. It bounds these chains with a potential and builds its lower bound from the case of equality. The campaign of \cref{sec:chains} reached the same value in the opposite order: it started from explicit point sets, found the value as the limit of this construction, and then proved that no chain of disks exceeds this limit. Its proof also handles general position by a separate theorem: every Delaunay triangulation of a finite set can be imitated by points in general position with integer coordinates. The direct proof abandons the reduction of triangulations to chains of disks, the framework of Xia~\cite{xia2013} that has been widely followed ever since, and works on the triangulation itself. It thus reaches the exact value directly, and in this it differs fundamentally from the earlier work on the problem. Network access was turned off in both campaigns, and neither proof draws on the proof posted by Yutong Ai.
\end{remark}

\FloatBarrier
\subsection{The same questions without \sysname}
\label{sec:baseline}

We also gave the two questions to the language model alone, without \sysname, in two settings. In the first setting, the model was GPT-6.3 Astra Pro in the web interface of ChatGPT. In the second setting, a single agent used GPT-6.3 Astra through the Codex client, at the same reasoning effort as the agents of the campaigns. The single agent ended its session by itself on both questions, after 223 commands on the first question and 174 commands on the second.

\begin{table}[!ht]
\centering
\caption{The upper bounds on $C_D$ that the answers without \sysname\ report, and the value that \sysname\ proved.}
\label{tab:baseline}
\small
\begin{tabular}{@{}llc@{}}
\toprule
Question & Setting & Upper bound\\
\midrule
The exact value of $C_D$ & Web interface & $<1.5949$\\
 & Single agent & $<1.5949$\\
 & \sysname & $\Ustar$\\
\addlinespace[3pt]
The exact value, proved directly on triangulations & Web interface & $7/4$\\
 & Single agent & $1.8$\\
 & \sysname & $\Ustar$\\
\bottomrule
\end{tabular}
\end{table}

\textbf{None of the four answers determines the value} (\cref{tab:baseline}). On the first question, both answers end at an upper bound slightly below 1.5949. On the second question, they end at $7/4$ and $1.8$. The first claim of the direct campaign proved the upper bound 1.6657, and the campaign continued to $\Ustar$.

\FloatBarrier
\section{From the research tree to a machine-checked proof}
\label{sec:verification}

A campaign leaves its proof in the research tree, written in natural language. The two proofs of \cref{thm:main} are verified at three levels. Agents checked every claim during the campaigns (\cref{sec:checks}), both proofs are formalized in Lean~4 (\cref{sec:lean}), and programs verify their numerical steps with interval arithmetic (\cref{sec:numerics}).

\subsection{Checks during a campaign}
\label{sec:checks}

Every claim of a research tree is checked before another claim may build on it. The checker is a new agent, and its task is to refute the proof (\cref{sec:agents}). It compares the statement that was proved with the claim as it was proposed, verifies the proof step by step, and tests every citation against the cited claim or source. A computation counts as part of a proof only if it covers its whole domain in exact or outward-rounded arithmetic and stores its code and data (\cref{app:engine}).

In the two proofs of \cref{thm:main}, the checker of every claim whose proof contains such a computation ran the programs again. For example, claim 14 of the campaign through chains proves the upper bound with two programs. Its checker derived the formulas behind the programs again, recomputed the derivatives of the four equations by a second method, read both programs, ran the verification again, and obtained the stored output byte for byte.

\subsection{Formalization in Lean}
\label{sec:lean}

\textbf{Both proofs of \cref{thm:main} are formalized in Lean~4}~\cite{moura2021lean4} with the library Mathlib~\cite{mathlib2020}. Each formalization starts from the definitions of \cref{sec:result}: the Delaunay triangulations of a finite point set, including point sets with cocircular points, the distance along the edges, and the supremum $C_D$. Its main theorem takes the numerical facts of the proof as hypotheses and derives that $C_D$ equals the number defined by the equations of its campaign, that the supremum over point sets in general position has the same value, and that this value lies in the rational enclosure that the campaign proved. The formalization of the proof through chains has about 69 thousand lines, and that of the direct proof about 85 thousand lines. Both compile from source, and their main theorems use no axioms beyond the three standard axioms of Lean.

\subsection{Numerical steps}
\label{sec:numerics}

Both proofs contain numerical steps: enclosures of the solutions of the equations, and inequalities between explicit functions. Programs verify these steps with interval arithmetic. Every quantity is enclosed in an interval with outward rounding, and an inequality is verified on regions that together cover its whole domain, so that it holds at every point. In the proof through chains, a program proves that the four equations have exactly one solution in their box and encloses it as in~\eqref{eq:ustar}, with the ball arithmetic of the Arb library~\cite{johansson2017arb} at a precision of 200 bits. The four comparisons of its upper bound are verified on 7,887 regions, and the comparison that its lower bound needs on 5,955 regions. In the direct proof, the largest computation belongs to claim 62 and covers about 214 thousand regions. \Cref{app:oneshot} lists the programs, and they are available with the proofs.

\FloatBarrier
\section{Beyond one campaign: a line of research}
\label{sec:beyond}

A line of research is longer than one campaign: later campaigns build on what earlier ones established, and each campaign needs a question to start from. This section reports campaigns from the other two starting points of \cref{sec:starting}. \Cref{sec:continuing} reports campaigns that started from the claims of an earlier campaign. \Cref{sec:posing} describes how \sysname\ poses questions and reports ten questions on one topic, and \cref{sec:capcert} follows one of them to a complete study.

\subsection{Continuing from an earlier campaign}
\label{sec:continuing}

A campaign can start from the claims of an earlier campaign. The user lists the accepted sources of a problem (\cref{sec:starting}), and these can include established claims from the research tree of an earlier campaign. The agents of the new campaign use such a claim as it is stated, in the same way as a published theorem, and they must prove any extension of it. \textbf{A campaign that continues another one therefore cites its claims and does not repeat its work.}

\paragraph{Two campaigns in relay} The exact stretch factor was also obtained by two campaigns in relay. The earlier campaign studied a candidate value that we had proposed, the solution of five explicit equations (\cref{app:campaigns}). It proved that these equations have exactly one solution in a small box, and that the ratios of explicit chains of disks approach this solution from below. The later campaign listed three claims of the earlier campaign among its accepted sources, together with the three papers of \cref{sec:result}. In 73 agent tasks on a tree with 25 claims, it turned the chains into Delaunay triangulations and proved that no Delaunay triangulation has a stretch factor above the candidate value.

\paragraph{One campaign from a single claim} A further campaign received only one of these claims, the claim that the five equations have exactly one solution. Its problem excluded chains of disks, as in \cref{sec:direct}. In 137 agent tasks on a tree with 43 claims, it proved the same value directly on triangulations.

The candidate value of these campaigns is the number $\Ustar$ of \cref{thm:main}. The five equations and the four equations of \cref{thm:main} define the same number, because each system was proved to give $C_D$. \Cref{app:campaigns} states the five equations and gives the problems and the results of these campaigns.

\subsection{Posing the question}
\label{sec:posing}
\label{sec:questions}

\begin{figure}[t]
\centering
\begin{tikzpicture}[figfont, x=1cm, y=1cm,
  note/.style={font=\sffamily\scriptsize},
  qstep/.style={draw=loopred!80!black, fill=white, rounded corners=2pt, line width=0.8pt, text width=1.68cm, minimum height=1.5cm, align=center, inner sep=2.5pt, font=\sffamily\scriptsize},
  io/.style={qstep, draw=black, fill=black!4},
  redarrow/.style={flowarrow, draw=loopred!80!black}]
\foreach \d in {0.2,0.1} {\draw[draw=loopred!55!black, fill=loopred!3, rounded corners=3pt, line width=0.65pt] (2.55+\d,1.22-\d) rectangle (13.85+\d,3.78-\d);}
\draw[draw=loopred!75!black, fill=loopred!5, rounded corners=3pt, line width=0.8pt] (2.55,1.22) rectangle (13.85,3.78);
\node[font=\sffamily\footnotesize\bfseries, text=loopred!85!black, anchor=north west] at (2.67,3.70) {One loop poses one question; several loops run at the same time};
\node[qstep] (s1) at (3.62,2.32) {\textbf{Candidate questions}\\ listed and ranked};
\node[qstep] (s2) at (5.91,2.32) {\textbf{One question}\\ goal, first step, conjecture};
\node[qstep] (s3) at (8.20,2.32) {\textbf{First attempt}\\ an agent and a short campaign};
\node[qstep] (s4) at (10.49,2.32) {\textbf{Checks}\\ by up to two further agents};
\node[qstep] (s5) at (12.78,2.32) {\textbf{Four judges}\\ impact, novelty, feasibility};
\foreach \a/\b in {s1/s2, s2/s3, s3/s4, s4/s5} {\draw[redarrow] (\a) -- (\b);}
\node[io] (t1) at (0.93,4.25) {\textbf{Topic}\\ one paragraph};
\node[io] (t2) at (0.93,2.32) {\textbf{Survey}\\ literature, map of directions};
\draw[flowarrow] (t1) -- (t2);
\draw[flowarrow] (t2) -- (s1);
\node[io] (o1) at (15.38,2.32) {\textbf{Scored questions}};
\node[qstep, draw=solverblue!85!black, fill=solverblue!6] (o2) at (15.38,0.02) {\textbf{Campaign}\\ on the chosen question};
\draw[flowarrow] (s5) -- (o1);
\draw[flowarrow] (o1) -- node[left, note, align=right] {the user\\ chooses} (o2);
\end{tikzpicture}
\caption{The question loop: from a topic to scored questions, and from a chosen question to a campaign.}
\label{fig:loop}
\end{figure}
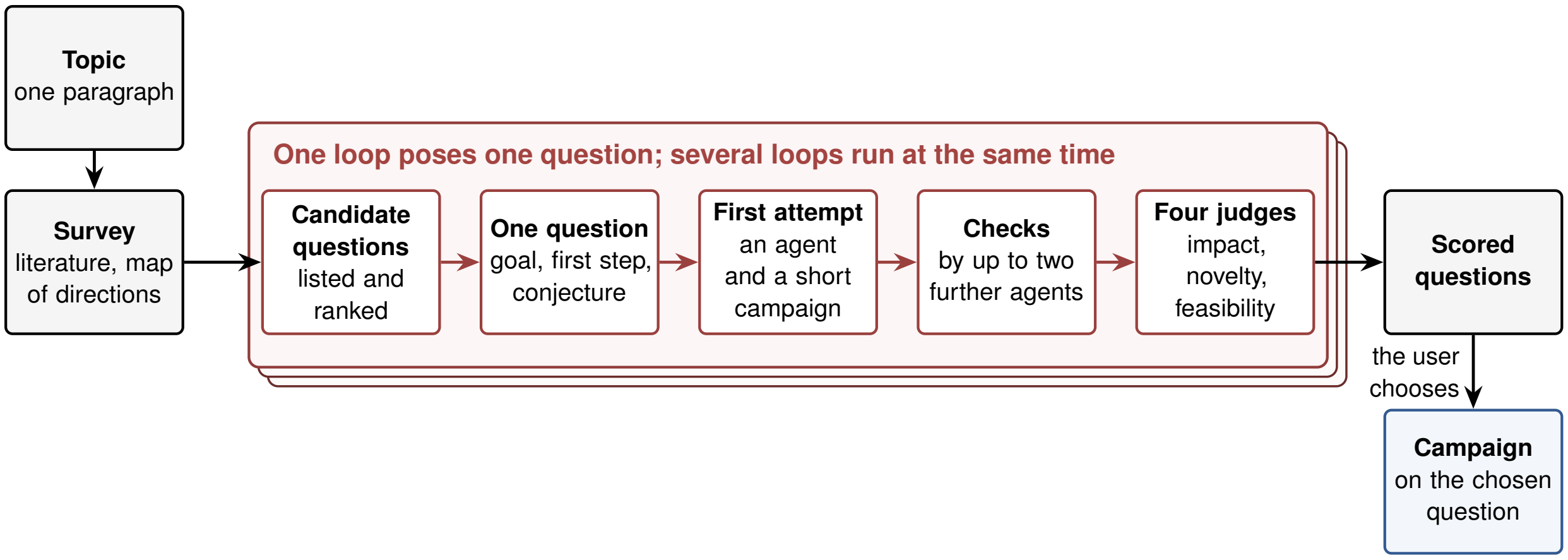

To pose questions, \sysname\ starts from one paragraph in which the user describes a topic (\cref{fig:loop}). It first surveys the literature on the topic and compiles a map of directions (\cref{app:questions}). It then runs several loops at the same time, and each loop poses one question.

A loop passes through the five boxes of \cref{fig:loop} from left to right. A loop first lists and ranks candidate questions from the literature, and it writes out one of them in full. A question has three parts: a goal that matters to practice or to a field, a first step towards this goal that can be attempted now, and a conjecture about the answer to the first step. The loop then searches the literature for an existing answer to the first step. The first attempt follows. One agent tries to answer the first step, and for a theoretical question the engine also runs a short campaign on it. If an attempt claims an answer, up to two further agents check the claim, and the second does not see the report of the first. Four judges then score the question, and one of them can reject it for a fatal flaw. The judges read the record of the attempt together with the statement of the question. \Cref{sec:standards} states the standard of a first attempt and the criteria of the judges.

The user chooses among the scored questions. A chosen question becomes the problem of a full campaign once the user has approved its statement.

We gave \sysname\ one paragraph on a topic: the use of Delaunay triangulations, with their duals and generalizations, to analyse, compress, compare or align the representations of large models. With these loops, \sysname\ posed ten questions on this topic. \Cref{sec:standards} states how a question is attempted and scored, \cref{sec:ten} reports the ten questions, and \cref{sec:twoattempts} compares first attempts by a single agent with first attempts by a short campaign.

\subsubsection{How a question is attempted and scored}
\label{sec:standards}

\paragraph{The standard of a first attempt} A question consists of a goal, a first step towards the goal, and a conjecture about the answer to the first step. The first attempt targets the first step. After the attempt, the question is either \textbf{answered} or \textbf{open}. It is answered if the attempt answers the first step as it was asked: the attempt determines the value, decides the property in the range that the question specifies, or gives the construction and proves the properties that the question requires. For a hypothesis, the attempt must carry out the experiment that the question specifies and obtain a clear result. An attempt that only refutes the conjecture leaves the question open.

An attempt that claims an answer is checked by further agents. The first check verifies every step of the proof and runs every computation again. It also verifies that the claim answers the first step as it is written, and not only a special case or the conjecture. For a theoretical question, a second check follows, and its agent does not see the first check. This agent first tests the claimed answer on small instances with its own programs and then reads the proof line by line. A step that it cannot verify counts as a gap. For a hypothesis, one agent repeats the experiment. A question counts as answered only if every check confirms the claim.

\paragraph{The criteria of the judges} Four judges then score the question on a scale from 1 to 10. Every judge is a new agent, and it reads the statement of the question together with the record of the first attempt and its checks. \Cref{tab:criteria} lists the six criteria that decide the score and the recommendation. One judge scores the importance of the goal, the impact of the answer and the fit to the topic. A second judge scores novelty and precision, and a third scores feasibility. The fourth judge is a referee that looks for flaws. It scores all six criteria, and it can declare a fatal flaw, for which it must name a source, a number, a false statement or a step of a proof. The value of a criterion is the mean over the judges that score it.

\begin{table}[!ht]
\centering
\caption{The criteria of the judges, the weight of each criterion in the score, and its threshold.}
\label{tab:criteria}
\small
\begin{tabularx}{\textwidth}{@{}l X c c@{}}
\toprule
Criterion & What the judges assess & Weight & Threshold\\
\midrule
Importance of the goal & How much practice or a field would gain if the goal were reached & 0.4 & 7\\
Impact of the answer & How much of the goal an answer to the first step would settle & 0.4 & 7\\
Fit to the topic & Whether the question depends on the objects of the topic and keeps its content at the scale of real systems & 0.2 & 6\\
Novelty & Whether the first step is new, or already answered or posed in the literature & -- & 5\\
Feasibility & Whether there is a credible way to make progress on the first step & -- & 5\\
Precision & Whether the first step is stated so that an answer can be recognized without ambiguity & -- & 6\\
\bottomrule
\end{tabularx}
\end{table}

The \textbf{score of a question} is the weighted geometric mean of importance, impact and fit, with the weights 0.4, 0.4 and 0.2. Under a geometric mean, a high value of one criterion does not offset a low value of another. Novelty, feasibility and precision do not enter the score, and each of the six criteria has a threshold. \sysname\ \textbf{recommends} a question if the question meets all six thresholds and the referee has declared no fatal flaw. For an answered question, the judges score the impact of the answer that was found.

\subsubsection{The ten questions}
\label{sec:ten}

\Cref{tab:questions} lists the ten questions in the order of their scores, and each of them came from a separate loop. Eight questions are theoretical (T in the table), and two are hypotheses to be tested by experiment (E). The columns Goal, Impact and Fit give the values of the three criteria that form the score. The scores lie between 4.9 and 7.8. \textbf{Four questions were answered in their first attempts, and three questions are recommended}, namely those of rows 1 to 3. The question of row 10 has the lowest score, and the referee declared a fatal flaw in it.

\begin{table}[!ht]
\caption{The ten questions that \sysname\ posed, the outcomes of their first attempts, and their scores out of 10.}
\label{tab:questions}
\footnotesize
\begin{tabularx}{\textwidth}{@{}r >{\raggedright\arraybackslash}X c c c c c c@{}}
\toprule
 & Question & Kind & First attempt & Goal & Impact & Fit & Score\\
\midrule
1 & How many document embeddings does a trustworthy upgrade decision require? & T & open & 8.0 & 7.5 & 8.0 & 7.8\\
2 & Can four-bit embeddings preserve answer sets that FP16 makes impossible at the same storage cost? & E & answered & 7.0 & 7.5 & 9.5 & 7.6\\
3 & How many values must a reusable attention index retrieve? & T & answered & 7.0 & 8.0 & 8.0 & 7.6\\
4 & How many Hadamard passes make two-bit feedback regret predictable? & T & open & 6.5 & 7.0 & 8.0 & 7.0\\
5 & How much router data can certify recovery after a mixture switch? & T & open & 7.0 & 6.5 & 7.5 & 6.9\\
6 & How many near misses can one vector screen before MaxSim reranking? & T & open & 7.5 & 6.0 & 7.0 & 6.8\\
7 & What mean KL protects 99\% of next-token decisions? & T & answered & 6.0 & 7.0 & 7.5 & 6.7\\
8 & Can one 4,096-byte embedding preserve nine matches across changing catalogues? & T & open & 7.0 & 6.0 & 7.0 & 6.6\\
9 & How many exact keys must a compressed language-model memory read? & T & answered & 6.0 & 7.0 & 6.5 & 6.5\\
10 & Can attention-cell crossings preserve changed chart answers at lower serving cost? & E & open & 6.5 & 4.0 & 4.0 & 4.9\\
\bottomrule
\end{tabularx}
\end{table}

\paragraph{An example} The question of row 3 shows the three parts of a question and the form of an answer. A decoder that serves a long prompt can draw one random number for each of its $n$ stored keys, build one search index from these numbers, and then read only $m$ of the $n$ values for each query. The known guarantee for this method covers queries that are fixed in advance, whereas the later queries of a decoder depend on what the same index returned earlier. The goal is a number of values to read that remains valid under this dependence. The first step asks for the least such number $M$, up to constant factors, at which the relative error of the attention sums stays below $\varepsilon$ with probability $1-\delta$ for all queries of a domain at once. The domain has dimension $d$ and diameter $R$ in the space of scores, and each random number has $b$ bits. The conjecture gave a formula for $M$ when $R\ge 1$. The short campaign of the first attempt proved matching upper and lower bounds for all values of the parameters:
\[
 M=\Theta\bigl(\min\{n,\ \max\{P,D\}\}\bigr),\qquad P=\frac{\log(1/\delta)}{\varepsilon^{2}}+\frac{n\,2^{-b}}{\varepsilon}.
\]
Here $P$ accounts for the noise at a single query and for the finite number of random bits, and $D$ is an explicit term in $d$ and $R$ that accounts for the change of the scores over the domain. This result confirms the conjecture for $R\ge 1$ and determines $M$ for smaller $R$ as well. It also decides the case that the question had named: for $n=131{,}072$ keys, reading one eighth of the values is not enough in any of the four settings that the question lists. Both checks confirmed the answer.

The question of row 1 has the highest score and is open. It asks how many documents a retrieval team must encode with a new embedding model before it can decide reliably whether the model justifies rebuilding its index. The question of row 2 later became the study of \cref{sec:capcert}.

\subsubsection{First attempts by a single agent and by a short campaign}
\label{sec:twoattempts}

\begin{figure}[!ht]
\centering
\begin{tikzpicture}[figfont, x=1.1cm, y=1.08cm,
  note/.style={font=\sffamily\scriptsize},
  head/.style={font=\sffamily\footnotesize\bfseries},
  outcome/.style={rounded corners=2pt, line width=0.8pt, minimum width=1.72cm, minimum height=0.58cm, inner sep=1pt, font=\sffamily\scriptsize, text height=1.45ex, text depth=0.45ex},
  ok/.style={outcome, draw=okgreen!85!black, fill=okgreen!16},
  bad/.style={outcome, draw=loopred!85!black, fill=loopred!12},
  none/.style={outcome, draw=black, densely dashed},
  agent/.style={circle, draw=black, fill=black!6, minimum size=5.2mm, inner sep=0pt, line width=0.8pt},
  tn/.style={circle, draw=solverblue!85!black, fill=solverblue!16, minimum size=2.5mm, inner sep=0pt, line width=0.65pt},
  te/.style={draw=solverblue!60!black, line width=0.65pt}]
\draw[draw=black, fill=black!2, rounded corners=3pt, line width=0.65pt] (3.25,-3.35) rectangle (8.45,1.02);
\draw[draw=solverblue!70!black, fill=solverblue!4, rounded corners=3pt, line width=0.65pt] (8.85,-3.35) rectangle (14.35,1.02);
\node[head] at (5.85,0.72) {Single agent};
\node[head, text=solverblue!80!black] at (11.6,0.72) {Short campaign of \sysname};
\node[note] at (5.35,0.22) {first check};
\node[note] at (7.35,0.22) {second check};
\node[note] at (11.25,0.22) {first check};
\node[note] at (13.25,0.22) {second check};
\foreach \y/\row/\name/\ca/\cb/\ta/\tb in {
  -0.55/3/{attention index}/ok/bad/confirmed/gap,
  -1.65/7/{bound on mean KL}/ok/bad/confirmed/gap,
  -2.75/9/{memory reads}/bad/none/rejected/{not run}} {
  \node[anchor=west, align=left, font=\sffamily\scriptsize, inner sep=0pt] at (0.35,\y) {\textbf{Row \row}\\ \name};
  \node[agent] (a\row) at (3.85,\y) {};
  \edef\outcomenodes{\noexpand\node[\ca] (a1\row) at (5.35,\y) {\ta}; \noexpand\node[\cb] (a2\row) at (7.35,\y) {\tb};}
  \outcomenodes
  \draw[flowarrow] (a\row) -- (a1\row);
  \draw[flowarrow] (a1\row) -- (a2\row);
  \begin{scope}[shift={(9.55,\y)}]
    \node[tn] (r) at (0,0.27) {};
    \node[tn] (c1) at (-0.36,-0.05) {};
    \node[tn] (c2) at (0,-0.05) {};
    \node[tn] (c3) at (0.36,-0.05) {};
    \node[tn] (g1) at (-0.36,-0.37) {};
    \node[tn] (g2) at (0.36,-0.37) {};
    \draw[te] (r) -- (c1) (r) -- (c2) (r) -- (c3) (c1) -- (g1) (c3) -- (g2);
  \end{scope}
  \node[ok] (b1\row) at (11.25,\y) {confirmed};
  \node[ok] (b2\row) at (13.25,\y) {confirmed};
  \draw[flowarrow] (10.12,\y) -- (b1\row);
  \draw[flowarrow] (b1\row) -- (b2\row);
}
\end{tikzpicture}
\caption{The checks of the answers that a single agent and a short campaign gave to the same three questions.}
\label{fig:twoattempts}
\end{figure}
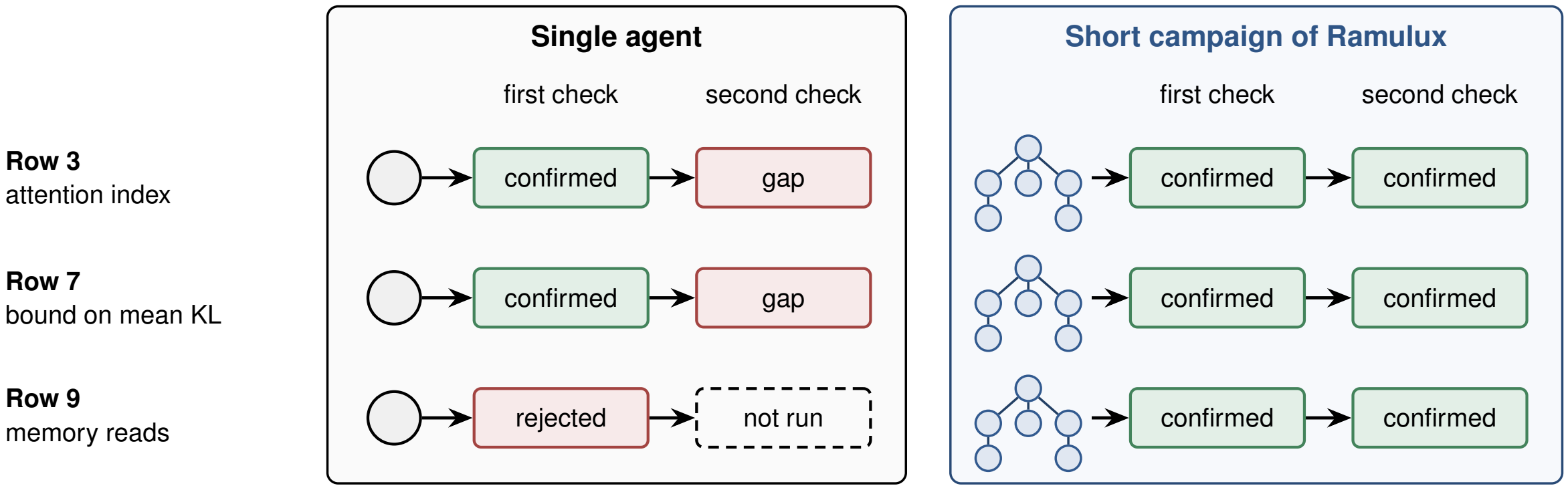

For each of the eight theoretical questions, the first step was attempted twice: once by a single agent, and once by a short campaign of \sysname, which ran 17 or 18 agent tasks. Both used the same language model at the same reasoning effort. On five questions neither attempt claimed an answer, and these questions stayed open. On the other three, the questions of rows 3, 7 and 9, both attempts claimed an answer, and \cref{fig:twoattempts} shows the outcomes of the checks. \textbf{The answers of the short campaigns passed both checks on all three questions, and the answers of the single agents passed both checks on none.} The first check rejected one answer of a single agent, because the answer left out a comparison that the question required. The second check found a gap in the other two: a part of each answer relied on proofs and programs that were missing from the answer, and the check could not verify this part. A campaign stores the proof of every claim in the research tree together with its programs (\cref{sec:tree}), and the checks ran these programs again.

\FloatBarrier
\subsection{From a posed question to a complete study}
\label{sec:capcert}

The question of row 2 of \cref{tab:questions} grew into a complete study. The study concerns dense retrieval, in which an index stores one vector for each document and returns the documents whose vectors have the largest inner products with a query vector. It asks whether a given index can return the whole answer set of a query for any query vector at all, and it answers with a certificate for each query. We call its method \textbf{CapCert}.

\subsubsection{The question and its first attempt}
\label{sec:capcert-question}

The question came from a loop that started from one direction of the topic: how the Delaunay structure of a set of representations changes when the representations are perturbed or compressed. The agent that proposed the question linked this direction to retrieval. For unit vectors, the query vectors that return a given set of $k$ documents as their top $k$ form one cell of the order-$k$ Voronoi diagram of the document vectors, the dual of the Delaunay structure of order $k$~\cite{edelsbrunner2020higher}. The answer set of a query can therefore be retrieved in full exactly when its cell is not empty, and compressing the index can empty the cell. The question compared two ways to spend 64 bytes per document: 32 coordinates in half precision, or 128 coordinates of four bits each. Its first step was a test on the 512 queries of the QUEST benchmark~\cite{malaviya2023quest} that ask for a union of categories. The conjecture was that for at least half of them the wider index keeps the cell and the narrower index loses it, even when the narrower index is allowed to miss one answer.

In the first attempt, one agent built the indices with a public encoder~\cite{zhang2025qwen3}, wrote a program that decides each case with a proof, and found that the conjecture holds for 406 of the 512 queries. A second agent confirmed this outcome. The record of the attempt also named two ways to continue: to locate where retrievability changes between 64 and 128 coordinates as a function of the size of the answer set, and to compare the proved limits with what actual query encoders achieve. The judges gave the question a score of 7.6 out of 10, and the question met every threshold (\cref{tab:questions}).

\subsubsection{The campaign and the method}
\label{sec:capcert-method}

A campaign on this question then produced the study. The campaign developed the question in two ways. It replaced the single test by a general decision problem with proofs in both directions. It also extended the experiments from 512 queries and one encoder to 1,670 queries, to three encoders with 1,024 coordinates, Qwen3-Embedding-0.6B~\cite{zhang2025qwen3}, Jina-v3~\cite{sturua2024jina} and BGE-M3~\cite{chen2024bgem3}, and to three benchmarks.

\begin{figure}[t]
\centering
\begin{tikzpicture}[baseline=(current bounding box.north), font=\sffamily\footnotesize,
  ans/.style={circle, fill=solverblue!85!black, inner sep=0pt, minimum size=4.6pt},
  oth/.style={circle, fill=black!45, inner sep=0pt, minimum size=4.6pt},
  note/.style={font=\sffamily\scriptsize}]
\node[font=\sffamily\bfseries\normalsize] at (-0.15,4.25) {a};
\begin{scope}[shift={(0.2,0.55)}]
  \foreach \x/\y in {0.25/0.45, 0.70/1.15, 1.15/0.30, 0.35/1.70, 1.60/0.85, 0.95/0.75, 0.15/1.05, 1.85/0.25, 1.30/1.30} {\node[oth] at (\x,\y) {};}
  \foreach \x/\y in {2.05/2.10, 2.55/1.70, 1.85/2.60} {\node[ans] at (\x,\y) {};}
  \draw[densely dashed, black, line width=0.75pt] (0.55,2.75) -- (2.95,0.75);
  \draw[->, >={Stealth[length=2.3mm]}, line width=1.0pt, solverblue!85!black] (1.55,1.72) -- (2.20,2.50) node[pos=1.0, right, xshift=-1pt, yshift=2pt, font=\sffamily\scriptsize] {$q$};
  \node[note, anchor=north, align=center, text width=3.2cm] at (1.55,-0.12) {A query vector $q$ ranks\\ every answer first};
\end{scope}
\begin{scope}[shift={(3.95,0.55)}]
  \coordinate (a1) at (0.45,0.55); \coordinate (a2) at (2.60,0.95); \coordinate (a3) at (1.40,2.60);
  \coordinate (b1) at (0.40,1.95); \coordinate (b2) at (2.30,0.35); \coordinate (b3) at (2.75,2.20);
  \fill[solverblue!14] (a1) -- (a2) -- (a3) -- cycle;
  \draw[solverblue!75!black, line width=0.75pt] (a1) -- (a2) -- (a3) -- cycle;
  \fill[black!12, fill opacity=0.6] (b1) -- (b2) -- (b3) -- cycle;
  \draw[black!70, line width=0.75pt] (b1) -- (b2) -- (b3) -- cycle;
  \foreach \p in {a1,a2,a3} {\node[ans] at (\p) {};}
  \foreach \p in {b1,b2,b3} {\node[oth] at (\p) {};}
  \foreach \x/\y in {0.10/0.20, 2.95/0.10, 0.05/2.85} {\node[oth] at (\x,\y) {};}
  \node[star, star points=5, star point ratio=2.2, fill=loopred!85!black, inner sep=0pt, minimum size=6.5pt] (c) at (1.60,1.45) {};
  \node[note, anchor=north, align=center, text width=3.3cm] at (1.50,-0.12) {The two convex hulls share\\ a point: no $q$ separates them};
\end{scope}
\node[note, anchor=west] at (0.30,3.85) {\tikz[baseline=-0.6ex]{\node[circle, fill=solverblue!85!black, inner sep=0pt, minimum size=4.6pt] {};}\ answers\quad
  \tikz[baseline=-0.6ex]{\node[circle, fill=black!45, inner sep=0pt, minimum size=4.6pt] {};}\ other documents};
\end{tikzpicture}%
\hspace{0.35cm}%
\begin{tikzpicture}[baseline=(current bounding box.north), font=\sffamily\footnotesize]
\begin{axis}[
  width=8.3cm, height=5.3cm,
  symbolic x coords={a,b,c,d,e}, xtick=data,
  xticklabels={$32{\times}16$,$64{\times}8$,$128{\times}4$,$256{\times}2$,$512{\times}1$},
  ymin=0, ymax=108, ytick={0,25,50,75,100},
  ylabel={Queries with a retrievable answer set (\%)},
  xlabel={Coordinates $\times$ bits per coordinate (64 bytes per document)},
  tick label style={font=\sffamily\scriptsize}, label style={font=\sffamily\scriptsize},
  axis lines=left, axis line style={black, line width=0.7pt}, tick style={black, line width=0.6pt},
  ymajorgrids, grid style={black!18, line width=0.4pt},
  legend style={font=\sffamily\scriptsize, draw=none, fill=none, at={(0.99,0.03)}, anchor=south east, row sep=-1.5pt},
  legend cell align=left,
  enlarge x limits=0.08, clip=false]
\addplot[solverblue!48, line width=1.3pt, mark=*, mark size=1.8pt] coordinates {(a,75.6) (b,99.8) (c,100) (d,100) (e,100)};
\addplot[solverblue!62, line width=1.3pt, mark=square*, mark size=1.8pt] coordinates {(a,9.2) (b,74.4) (c,100) (d,100) (e,100)};
\addplot[solverblue!80, line width=1.3pt, mark=triangle*, mark size=2.3pt] coordinates {(a,1.5) (b,36.3) (c,99.8) (d,100) (e,100)};
\addplot[solverblue!55!black, line width=1.3pt, mark=diamond*, mark size=2.3pt] coordinates {(a,0.2) (b,9.5) (c,90.8) (d,100) (e,100)};
\addplot[black, line width=1.6pt, densely dashed, mark=o, mark size=2.2pt, mark options={solid}] coordinates {(a,22.9) (b,54.1) (c,97.4) (d,100) (e,100)};
\legend{2--5 answers (455 queries), 6--10 answers (348), 11--15 answers (402), 16--20 answers (465), all 1{,}670 queries}
\end{axis}
\node[font=\sffamily\bfseries\normalsize] at (-1.55,4.05) {b};
\end{tikzpicture}
\caption{The two outcomes of CapCert for one query (\textbf{a}), and the queries of QUEST whose whole answer set can be retrieved at 64 bytes per document (\textbf{b}).}
\label{fig:capcert}
\end{figure}
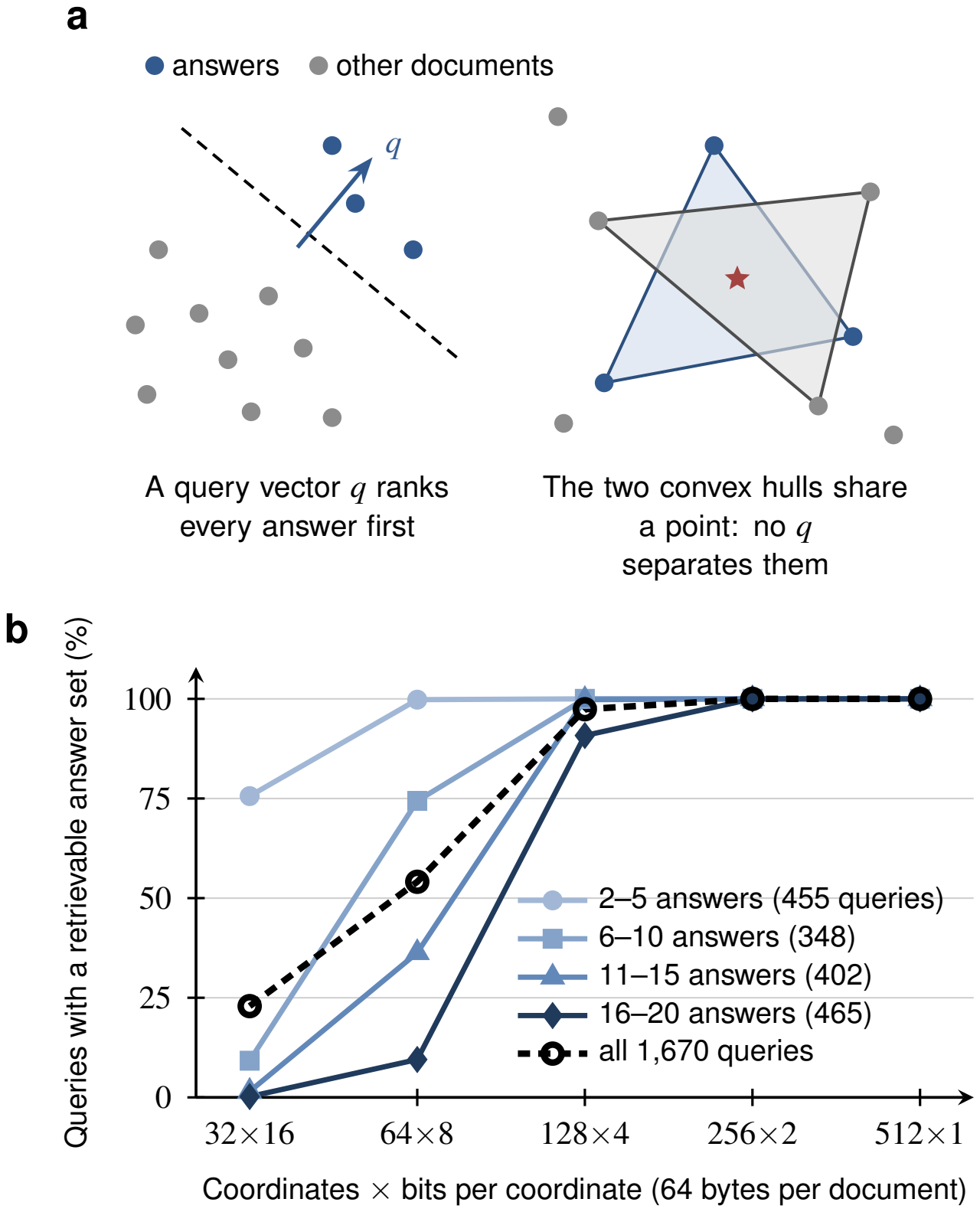

CapCert takes the document vectors as fixed. For a query with an answer set of $k$ documents, a depth $L$ and a target $t$, it decides whether some query vector places at least $t$ answers among its top $L$ documents. With $L=t=k$ this asks whether the whole answer set can be retrieved, with $t=k-1$ whether more than one miss is unavoidable, and with $t=k$ and growing $L$ how many candidates a reranker must receive. If the target can be reached, CapCert returns a query vector, and the ranking of the whole corpus under this vector is the proof (\cref{fig:capcert}a, left). If the target cannot be reached, CapCert returns a certificate. In the basic case the certificate is a point that lies both in the convex hull of the answers and in the convex hull of other documents (the star in \cref{fig:capcert}a, right). Every query vector gives this point a single score, so no query vector can rank all the answers above all those documents. A certificate needs at most $d+2$ documents in dimension $d$, and a separate program verifies it in exact rational arithmetic. Earlier work bounded the dimension that retrieval needs when the document vectors can be chosen freely~\cite{weller2026limit,wang2026r2k}, and it estimated from below what a fixed index permits, by optimizing one query vector for each query~\cite{wikum2026query}. The certificates add the opposite direction, a proof that a target is out of reach on a given index.

\subsubsection{Findings}
\label{sec:capcert-findings}

\paragraph{What the index permits and what the query encoder finds} The first finding separates two kinds of failure that measured recall does not distinguish. On QUEST, each index holds 325,427 documents, and 1,670 of the 1,727 test queries have 2 to 20 answers. On the full index of each encoder, every one of these queries has a query vector that retrieves its whole answer set, while the original queries achieve this for 11, 3 and 4 queries. Here \textbf{the index permits the result and the query encoder does not find it}. At 64 bytes per document \textbf{the index itself becomes the limit}, to a degree that depends on how the bits are spent. \Cref{fig:capcert}b shows this for five indices of 64 bytes per document built with the first encoder: for each index, it gives the percentage of the queries whose whole answer set some query vector retrieves, with the queries grouped by the number of their answers. Every query was decided, by a query vector or by a certificate. With 32 half-precision coordinates, the whole answer set can be retrieved for only 23--26\% of the queries. With 128 coordinates of four bits this percentage exceeds 97\%, and with 256 coordinates of two bits or 512 coordinates of one bit it is 100\% for all three encoders. One query asks for debut novels published in 1976 and has 11 answers. On the 32-coordinate index of the first encoder, CapCert found a query vector that places six of them in the top 11, and it proved with 1,650 certificates that no query vector places seven. On the index with 512 one-bit coordinates, one query vector places all 11 in the top 11. The original query finds none of the 11 among its top 100 on either index.

\paragraph{Two remedies} Two further findings concern remedies. A longer list of candidates does not repair the narrow index. For 548 of the 1,670 queries, no query vector brings all answers into the top 100 of the 32-coordinate index of the first encoder, whereas the 512-coordinate index of the same size admits all of them within the top $k$. The number of coordinates at which an index starts to fail also depends on the task. A reduction from 256 to 64 coordinates at full precision leaves all 1,000 queries of the LIMIT benchmark~\cite{weller2026limit} retrievable, and it makes 41.5--45.6\% of the QUEST queries unretrievable. Answer sets whose vectors point in many directions fail first. In a controlled experiment with 12 answers per set, sets drawn from three topics needed 1.77 times as many coordinates as sets drawn from one topic for half of the sets to be retrievable (95\% interval 1.56 to 1.95).

\paragraph{Use before training} The certificates can also rule out a training target before any training. On the 32-coordinate index of the first encoder, certificates for full retrieval and for retrieval with one miss show that no choice of query vectors exceeds a macro-averaged recall of 87.2\% at depth $k$. A target of 90\% is therefore out of reach for any change to the query encoder alone.

\paragraph{From the first attempt to the study} Both continuations that the first attempt had named are part of the study: the analysis by size of the answer set in \cref{fig:capcert}b, and the comparison with actual query encoders. \sysname\ posed the question of the study and gave the first evidence that the question was worth pursuing, and a campaign developed the question into a method with experiments on public benchmarks.

\FloatBarrier
\section{Discussion}
\label{sec:discussion}

\paragraph{Two observations on the design} Two observations from the campaigns of \cref{sec:campaign} bear on the design. First, \textbf{the decisive steps were taken where routes are decided}. In both campaigns, a selector found the evidence against the first candidate $1.5932512\ldots$ and a selector first computed $\Ustar$, each time in support of the claim that it proposed. Provers then proved these claims, and checkers checked the proofs. A selector decides on a route with the whole tree before it, and its report must support the proposed claim with evidence that can be checked (\cref{sec:rules}). Second, \textbf{the proof came from several routes, and the last of them was opened late}. In both campaigns, the route that closed the question was the last route to be opened, and its second claim was the closing claim. One of these routes was opened by a review, the other on a request of the root agent. Each closing claim rests on claims of earlier routes, which different agents had proved and which the research tree had kept.

\paragraph{A single agent and a campaign} Two comparisons in this paper set the language model alone against a campaign on the same task. On the two questions on the stretch factor, the answers of the model alone end at upper bounds slightly below 1.5949, at $7/4$ and at $1.8$, whereas the two campaigns proved the exact value (\cref{sec:baseline}). On the three posed questions that were answered in a first attempt, the answers of the short campaigns passed both independent checks, and the answers of the single agents did not (\cref{sec:twoattempts}). In both comparisons the single agent and the agents of the campaign used the same language model.

\paragraph{Human input} We wrote the statement of each problem on the stretch factor and chose its accepted sources. For the posed questions, we wrote the paragraph on the topic, chose the question that became a full campaign, and approved its statement.

\paragraph{Outlook} Nothing in the research tree or in the engine is specific to geometry: a campaign needs a question, a closure condition and accepted sources. We plan to run campaigns on open problems in other areas, and to connect more campaigns into one line of research.

\section{Conclusion}
\label{sec:conclusion}

We presented \sysname, a multi-agent system that serves as infrastructure for long-horizon research. \sysname\ keeps a line of research in a research tree that an ordinary program maintains, and this program enforces the rules that keep a long campaign directed at its question. Starting from the published bounds, one campaign determined the worst-case stretch factor of planar Delaunay triangulations, which had been open for nearly four decades, and a further campaign proved the same value directly on triangulations. Both proofs are formalized in Lean~4. Campaigns also connect into longer lines of research: campaigns continued from the claims of an earlier campaign, and a question that \sysname\ posed grew into a complete study of dense retrieval.

\section*{Data and code availability}
The source code of \sysname, the statements of the two problems of \cref{sec:campaign}, the two proofs of \cref{thm:main} with their formalizations in Lean~4, and the programs that verify their numerical steps are available at \repourl.

\bibliographystyle{unsrtnat}
\bibliography{refs}

\appendix

\section{Details of the engine and the protocol}
\label{app:engine}

\paragraph{Changes of the tree} Every change of the research tree is one transition of the engine. The engine tests the preconditions of the transition, writes the change, and validates the whole tree. If the validation fails, the change is undone. An accepted proof or report becomes read-only, and the engine records every transition in a journal.

\paragraph{The rules} The engine enforces 299 rules. Its code enforces 264 of them, and permissions enforce the other 35, for example through the tools that each kind of agent may call and the files that it may write. A report that would be rejected goes back to its agent with the field, file or line of each violation, and the agent can correct it and submit it again.

\paragraph{Repair of a proof} If a checker does not accept a proof, the node stays open. A new agent writes a revision next to the old proof and states which objection each change answers, and a checker that has seen no earlier revision of this node checks it. A repair keeps the claim.

\paragraph{Sources and computations} Agents use an accepted source as it is stated. A result from outside the accepted sources may be cited only from a peer-reviewed paper or a standard textbook, and the checker verifies that the source qualifies and that the cited statement matches it. A computation counts as part of a proof only if it states its proposition and its domain, covers the whole domain, uses exact or outward-rounded arithmetic, and stores its code and data. Sampling and ordinary floating-point experiments count as exploration only.

\section{Related work in detail}
\label{app:related}

This appendix extends \cref{sec:related}.

\paragraph{Systems that keep the state of the research outside the agents} Danus~\cite{liu2026danus} uses a shared graph of facts as the memory of the whole system. A main agent plans and coordinates, worker agents search in parallel, and a verifier checks each claim before the claim enters the graph. Every verified fact is stored with its proof and its dependencies. Its authors report six case studies in algebraic geometry, singularity theory and combinatorics. Arbor~\cite{jin2026arbor} has a long-lived coordinator and short-lived executors. The coordinator refines a persistent tree that links hypotheses, artifacts, evidence and distilled insights, and it manages the strategy over this tree. Arbor was evaluated on the optimization of research artifacts. Cogentic~\cite{cai2026cogentic} proves theorems in natural language. An orchestrator allocates independent provers to proof directions, the proofs pass an adversarial verification, and verified results enter a persistent ledger. Its authors report results in online learning, auction theory and mechanism design that domain experts verified. Kosmos~\cite{mitchener2025kosmos} shares a structured world model between an agent for data analysis and an agent for literature search. \sysname\ shares with these systems the principle that the state of the research is kept outside the agents. It differs in what a line of attack is and in the rules by which a campaign leaves one.

\paragraph{Lines of attack and the rules for leaving them} Several systems record lines of attack as objects of their own. In Stellar Colosseum~\cite{lin2026stellar}, a strategy card states one main route and up to two alternatives, and a gate decides when a route is decomposed into subproblems. SEEK-MATH~\cite{liu2026seekmath} keeps claims, definitions, ideas and plans as separate versioned objects, and it records a line of attack as an idea. Euler~\cite{chen2026euler} records each candidate route with the premises that it still lacks. Pharos~\cite{pharos2026} adds a board of routes to a graph of verified facts, and Ansatz~\cite{jiang2026ansatz} keeps plans, directions and dead ends in a second graph beside its graph of facts. CAIRN~\cite{xu2026cairn} links findings and intended probes in one graph, Zero~\cite{pelleriti2026zero} writes the research procedure as a workflow that can be executed, and in GitSwarm~\cite{shah2026gitswarm} different lines of attack are branches of a shared repository. In these systems a line of attack is a plan, a hypothesis or a task, and the verified results are recorded beside it. Several of them share results between lines of attack~\cite{pharos2026,liu2026seekmath,huang2026counterexample}. In \sysname, a line of attack exists only as a route: a path of claims, each of which was proved and checked before the next one built on it.

Some systems fix a rule for leaving a line of attack, and these rules count failures. A detector of Arbor counts consecutive experiments without improvement, and by default it warns after three and stops after eight~\cite{jin2026arbor}. The controller of SEEK-MATH asks the researcher how to proceed after a set number of failed plans or rejected proofs~\cite{liu2026seekmath}. AFTD, in which a proof assistant decides every result, ends a long campaign after its fifth session once two sessions in a row have not proved its key step~\cite{wang2026aftd}. The rules of \sysname\ do not wait for a failure (\cref{sec:rules}). Every route is reviewed at every third claim, against a return to an earlier claim and against a new route at the root. In the two campaigns of \cref{sec:campaign}, all 26 reviews found that their route had advanced, and seven of them left it.

\paragraph{Systems that prove theorems} Aletheia~\cite{feng2026aletheia} generates, verifies and revises solutions in natural language. In an evaluation on 700 open Erd\H{o}s problems, it solved four of them autonomously. Nexus~\cite{tsoukalas2026nexus} searches for formal proofs with a proof assistant, and it resolved 9 of 353 open Erd\H{o}s problems. ProofCouncil~\cite{schmitt2026proofcouncil} pairs an author with critics and solved 6 of the 10 problems of the FirstProof set. QED~\cite{an2026qed} decomposes a problem and gives the parts to prover and verifier agents. \sysname\ works with proofs in natural language and with certified computations, so its agents can cite published results as they are. A checker verifies each proof during a campaign, and the two proofs of \cref{thm:main} are also formalized in Lean~4 (\cref{sec:lean}).

\paragraph{Systems built for breadth} Bolzano~\cite{zamecnik2026bolzano} runs prover agents in parallel with a verifier agent, and it maintains a research state that people can read. Its authors extracted about 3,800 open problems from four sets of papers and report solutions to about 200 of them. LAIF~\cite{senge2026laif} lets agents select open questions that recent papers state. Its workflow engine runs verifiers that the agents do not control, and its authors report 264 results in 44 fields. LoopGT~\cite{zhao2026loopgt} works in game theory. Its agents survey the literature for open problems, a proof assistant checks the proofs, and later rounds build on earlier results. AlphaEvolve~\cite{novikov2025alphaevolve} and FunSearch~\cite{romeraparedes2024funsearch} search over programs, and FunSearch found new constructions in extremal combinatorics. These systems answer many questions, each with one result or a few. A campaign of \sysname\ studies one question whose answer needs many results that depend on one another. For example, the direct proof consists of eleven claims from seven of the 15 routes of its campaign (\cref{fig:tree-direct}).

\paragraph{Research ideas from language models} The AI Scientist~\cite{lu2024aiscientist} generates ideas, writes code, runs experiments, writes a paper and simulates its review, and a manuscript of its second version passed peer review at a workshop~\cite{yamada2025aiscientistv2}. The AI co-scientist~\cite{gottweis2026coscientist} generates, criticises and refines hypotheses in tournaments, and Robin~\cite{ghareeb2026robin} combines agents for literature search and for data analysis. Hypotheses that these two systems proposed were later supported by laboratory experiments. One agent generated 665 research problems in differential geometry~\cite{chen2026problems}. In studies of generated ideas, experts who read only the statements judged the generated ideas more novel than ideas written by experts~\cite{si2024ideas}, and the review scores fell once researchers had carried the ideas out~\cite{si2025gap}. A part of the generated research documents borrowed from existing work~\cite{gupta2025plagiarism}. The ratings of the same idea by researchers on two occasions agreed only moderately~\cite{zhang2025drift}. For these reasons \sysname\ assesses a question only after a first attempt. Further agents check the outcome of the attempt, and the judges read the record of the attempt when they score the question (\cref{sec:posing}).

\section{Details of the two campaigns of \texorpdfstring{\cref{sec:campaign}}{Section 3}}
\label{app:oneshot}

\paragraph{The equations that define $\Ustar$} Let $H$ be the solution of $\cos H=H$ in $(0,1)$. For $0<r<\pi$, let $w(r)$ be the number in $(0,r)$ with $w(r)+\sin w(r)=r-\sin r$, and put
\[
d(r)=r-w(r),\qquad \rho(r)=\frac{\sin w(r)}{\sin r}.
\]
The unknowns are four real numbers $C$, $g$, $q$ and $t$. Write $A(s)=C\cos s$ and $B(s)=C\sin s$, and let $T$ be the solution of the differential equation
\begin{equation}
T'=\frac{(1-T^2)\,(1-B-AT)}{1-B-3AT+(2+B)\,T^2},\qquad T(g)=t,
\label{eq:profile}
\end{equation}
in which $T$, $A$ and $B$ are functions of $s$. Define the functions
\[
V=\frac{1-2T^2+AT^3}{(1-T^2)^{3/2}}+\frac{B}{\sqrt{1-T^2}},\qquad Z=V-1-B,\qquad W=V+1+B
\]
of $s$, and for two variables $s$ and $r$ put
\[
\Phi(s,r)=Z(s)-\rho(r)\,W\bigl(-s-d(r)\bigr).
\]
The numbers $C$, $g$ and $t$ thus determine $T$ and with it the functions $V$, $Z$, $W$ and $\Phi$. The four equations are
\begin{equation}
W(-H)=0,\qquad \Phi(g,q)=0,\qquad \frac{\partial\Phi}{\partial s}(g,q)=0,\qquad \frac{\partial\Phi}{\partial r}(g,q)=0.
\label{eq:four}
\end{equation}

\paragraph{The solution} The system~\eqref{eq:four} has exactly one solution in the box of radius $10^{-10}$ in each coordinate around the point
\[
(C,g,q,t)=(1.593498601846173,\ -0.283907624539494,\ 0.712253165880650,\ 0.561160971069982),
\]
and $\Ustar$ is the first coordinate of this solution. On the interval that the equations use, $0<T<1$ and the denominator in~\eqref{eq:profile} is negative. Claim 14 of the campaign through chains proves these statements with a validated integration of~\eqref{eq:profile} and a contraction test on the box. The same computation gives the bounds~\eqref{eq:ustar} and
\begin{align*}
-0.283907624545059410&<g<-0.283907624545059409,\\
0.712253165885382071&<q<0.712253165885382072,\\
0.561160971073498774&<t<0.561160971073498775.
\end{align*}

\paragraph{The equations of the direct campaign} The direct campaign wrote its equations in other variables. Let $x_0=\pi/2-H$. For a real number $C$, let $K$ be the solution of
\[
K(x_0)=C\cos x_0-1,\qquad
K'(x)=\min_{0<j<\pi/2}\Bigl(\frac{K(x)}{\sin j}-\frac{\tan(j/2)}{2\cos j}\,\bigl(1+C\cos(x+j)\bigr)\Bigr),
\]
and for two directions $x$ and $y$ with $b=\pi-x-y$ put
\[
R(b)=\arcsin\frac{b}{2\cos(b/2)}-\frac b2,\qquad
\kappa(b)=\frac{\sin R(b)}{\sin\bigl(b+R(b)\bigr)},\qquad
M(x,y)=K(x)-\kappa(b)\,\bigl(1-C\cos y+K(y)\bigr).
\]
The unknowns are $C$, $x$ and $y$, and the three equations are $M=\partial M/\partial x=\partial M/\partial y=0$. Claim 35 of the direct campaign proves that they have exactly one solution in the box
\[
[1.59349860,\,1.59349861]\times[1.28688,\,1.28690]\times[1.17180,\,1.17182],
\]
and the closing claim proves $1.593498601845181<C<1.593498601847181$ for this solution. The substitution $s=x-\pi/2$ turns this system into the system~\eqref{eq:four}: the function $T(s)$ is the sine of the angle $j$ that attains the minimum, $Z(s)=2K(x)$, $W(s)=2\bigl(1-C\cos x+K(x)\bigr)$ and $\Phi=2M$, and the equation $W(-H)=0$ is the initial value of $K$. The two solutions correspond by $x=g+\pi/2$ and $y=\pi/2-g-d(q)$.

\paragraph{What the equations say} The equations describe the chain of disks with the largest ratio (\cref{sec:chains}). Call the gain of a piece of a path its length minus $C$ times its progress in the direction from one end of the chain to the other. The variable $s$ is the direction of a gate. The function $V(s)$ is the largest gain that is possible behind a gate of direction $s$, in units of half the length of the gate, and $Z$ and $W$ measure this gain from the two ends of the gate. The function $\Phi(s,r)$ is what a switch of half angle $r$ at this gate loses against the best continuation. The last three equations say that the best switch, at $(s,r)=(g,q)$, loses nothing, and the first equation says that the total gain of the best chain is zero. The number $H$ comes from the central disk of the chain: by symmetry, its first gate has the direction $-H$.

\paragraph{The two problems} Both problems ask: \emph{``What is the exact value of the worst-case stretch factor $C_D$ of Delaunay triangulations of finite planar point sets?''} The second problem also asks whether both bounds can be proved \emph{``directly on finite planar Delaunay triangulations, without passing through multi-disk chains or abstract circular-arc ladder models''}, and it requires such proofs. These chains and ladder models are the chains of disks of this paper. The closure condition of the first problem reads: \emph{``Give a real number $C$, specified by explicit equations together with a certified rational enclosure, and prove both statements below. Then $C_D=C_D^{\mathrm{gp}}=C$. For every finite point set $S$, every Delaunay triangulation $\mathcal{D}$ of $S$ and all $u,v\in S$, $d_{\mathcal{D}}(u,v)\le C\lVert u-v\rVert$. For every $\varepsilon>0$ there is a finite point set in general position whose Delaunay triangulation has stretch factor greater than $C-\varepsilon$. A point set that attains $C$ is not required.''} Here $C_D^{\mathrm{gp}}$ is the supremum over point sets in general position. The closure condition of the second problem asks for the same two statements with direct proofs. Both problems accept computations in exact rational arithmetic or in interval arithmetic with outward rounding that can be run again from stored inputs. Both ask the campaign to pursue the two bounds until the exact value is determined, and not to make repeated small numerical improvements within one framework its main focus.

\paragraph{Settings} All agents of the two campaigns used the language model GPT-6.3 Astra (\texttt{gpt-6.3-astra}) of OpenAI at the reasoning effort \texttt{max}, and they called the model through the Codex command-line client~\cite{codex2025}. Up to eight agent tasks ran at the same time. Network access was turned off for the agents.

\paragraph{The tracked bounds} \Cref{tab:tracked} lists the claims that changed a tracked bound, which are the data of \cref{fig:progress}. A tracked bound is a rational number, and an irrational bound is recorded by a rational number on its safe side.

\begin{table}[!ht]
\centering
\caption{The claims that changed a tracked bound in the two campaigns of \cref{sec:campaign}.}
\label{tab:tracked}
\small
\begin{tabular}[t]{@{}lll@{}}
\toprule
\multicolumn{3}{@{}l}{Campaign through chains}\\
\midrule
Claim & Bound & Value\\
\midrule
start & lower & 1.5932\\
start & upper & 1.59485994\\
1 & lower & 1.593251\\
8 & lower & 1.593496\\
9 & upper & 1.5936\\
14 & upper & 1.593498601846181498\\
16 & lower & 1.593498601846181\\
21 & lower & 1.59349860184618149\\
22 & lower & 1.593498601846181497\\
\bottomrule
\end{tabular}
\qquad
\begin{tabular}[t]{@{}lll@{}}
\toprule
\multicolumn{3}{@{}l}{Direct campaign}\\
\midrule
Claim & Bound & Value\\
\midrule
start & lower & 1.5932\\
start & upper & 2.42\\
1 & upper & 1.665644404110\\
2 & lower & 1.593250410145\\
4 & upper & 1.659982633366\\
5 & lower & 1.593250776846\\
7 & lower & 1.593251169848\\
8 & upper & $829991316683/500010000000$\\
11 & upper & 1.59485994\\
13 & lower & 1.59325124877\\
31 & lower & 1.59349643785729585\\
35 & lower & 1.593498601845181\\
75 & upper & 1.593498601847181\\
\bottomrule
\end{tabular}
\end{table}

\paragraph{Computations} In the proof through chains, the programs of claim 14 use the ball arithmetic of the Arb library~\cite{johansson2017arb} at a precision of 200 bits. They prove that the system~\eqref{eq:four} has exactly one solution in its box, enclose the solution of~\eqref{eq:profile} on 955 intervals, and verify the four comparisons of the upper bound on $1{,}236+3{,}968+139+2{,}544=7{,}887$ regions. The program of claim 18 uses intervals whose ends are multiples of $10^{-42}$. It verifies the conditions under which the optimization problem of the arms has exactly one maximum, and it verifies on 5,955 regions that the labels along the boundary of the limiting figure change by at most 1.30 times the distance. In the direct proof, the program of claim 35 proves with the same library that the three equations of the direct campaign have exactly one solution in their box. The programs of claims 41 and 51 extend the solution of its differential equation in 1,238 validated steps and verify the comparisons for short and for long arcs. The program of claim 62 computes in integers, on intervals whose ends are multiples of $2^{-44}$. It verifies nine groups of sign conditions on 175,105 regions and one further comparison on 38,832 regions. The checkers of these claims ran the programs again (\cref{sec:checks}).

\section{Details of the campaigns of \texorpdfstring{\cref{sec:continuing}}{Section 5.1}}
\label{app:campaigns}
\label{app:ustar}

\paragraph{The five equations} The candidate value of \cref{sec:continuing} is defined by five equations. Let $D$ be the solution of $\cos D=D$ in $(0,1)$, and write $d_x=\sqrt{1-x^2}$. For a real number $U>1$, define
\begin{align*}
F(\theta,x)&=\frac{1-Ux\cos\theta}{d_x}+U\,d_x\sin\theta,\\[2pt]
G(\theta,x)&=\frac{(1-x^2)\,\bigl[1-U(x\cos\theta+\sin\theta)\bigr]}{1+2x^2-U\,\bigl[3x\cos\theta+(1-x^2)\sin\theta\bigr]}.
\end{align*}
For a real number $\sigma_0$, let $\sigma$ be the solution of the differential equation
\begin{equation}
\sigma'(\theta)=G\bigl(\theta,\sigma(\theta)\bigr),\qquad \sigma(-D)=\sigma_0,
\label{eq:ode}
\end{equation}
and put
\[
f(\theta)=F\bigl(\theta,\sigma(\theta)\bigr)-\sigma(\theta)\,\frac{\partial F}{\partial x}\bigl(\theta,\sigma(\theta)\bigr).
\]
For real numbers $p$, $s$ and $t$, put $q=-p-s-t$ and
\begin{align*}
J&=\arcsin s-\arcsin t-s-t,\\
N&=\arcsin s-\arcsin t-U\,(d_t\cos q-d_s\cos p)+t\,f(q)-s\,f(p).
\end{align*}
The five equations are
\begin{equation}
J=0,\quad\ N=0,\quad\ \frac{\partial N}{\partial p}=0,\quad\
\frac{\partial N}{\partial s}\,\frac{\partial J}{\partial t}-\frac{\partial N}{\partial t}\,\frac{\partial J}{\partial s}=0,\quad\
f(-D)+1-U\sin D=0,
\label{eq:five}
\end{equation}
and the five unknowns are $U$, $\sigma_0$, $p$, $s$ and $t$. In the partial derivatives, $N$ is a function of $p$, $s$ and $t$, with $q=-p-s-t$ substituted. The functions $\sigma$ and $f$ depend on $U$ and $\sigma_0$, and the fifth equation contains only these two unknowns.

\paragraph{The solution} The system~\eqref{eq:five} has exactly one solution in the box of radius $10^{-11}$ in each coordinate around the point
\begin{align*}
(U,\sigma_0)&=(1.5934986018461821,\ 0.87683692369486865),\\
(p,s,t)&=(-0.28390762454509216,\ 0.65354083008355601,\ 0.029354059313043454).
\end{align*}
The candidate value is the first coordinate of this solution, and it is the number $\Ustar$ of \cref{thm:main} (\cref{sec:continuing}). At the solution, $-D<q<p<0$, and the equations use $\sigma$ only on the interval $[-D,p]$, where its values lie between 0 and 1.

\paragraph{The earlier campaign} The earlier campaign established three claims that the later campaign received, each with a proof and a check. The first claim proves that the system~\eqref{eq:five} has exactly one solution in its box. Its proof encloses $\sigma$ and its derivatives with respect to $U$ and $\sigma_0$ by a validated integration of the differential equation~\eqref{eq:ode}, and it applies the Krawczyk test~\cite{krawczyk1969,moore1977} to the five equations. The same computation gives $1.59349860184618<\Ustar<1.59349860184619$. The second claim constructs chains of disks $Q_n$, $n\ge 0$, with $n$ switches in each half, and it proves that $\lvert P_n/L_n-\Ustar\rvert<12\cdot 20^{-n}$, where $P_n$ and $L_n$ are the path length and the distance of $Q_n$. The third claim proves that $P_n<\Ustar L_n$ for every $n$.

\paragraph{The later campaign} The accepted sources of the later campaign were these three claims, our earlier paper with the upper bound 1.5949 and its reduction from triangulations to chains~\cite{mo2026delaunay}, and the two papers with the lower bounds~\cite{xiazhang2011,bose2011}. Its closure condition asks for a real number given by explicit equations with a certified rational enclosure, and for checked proofs of the upper bound and of the lower bound for this number. The problem states that the three claims bound chains only, and that a bound for chains becomes a bound for Delaunay triangulations only through a proved transfer: the reduction of our earlier paper transfers upper bounds, and no accepted source transfers lower bounds.

\begin{figure}[!ht]
\centering
\begin{tikzpicture}[font=\sffamily\scriptsize, x=1.16cm, y=0.70cm]
\node[tsh, tcl] (n0) at (0,-4) {0};
\node[tlo, tcl, trt] (n1) at (1,0) {1};
\node[tup, tcl] (n2) at (1,-1) {2};
\node[tup, tcl] (n8) at (2,-1) {8};
\node[tup, trt] (n13) at (3,-1) {13};
\node[tup] (n20) at (3,-2) {20};
\node[tup, top] (n22) at (4,-2) {22};
\node[tup] (n3) at (1,-3) {3};
\node[tup] (n6) at (2,-3) {6};
\node[tup] (n11) at (3,-3) {11};
\node[tup] (n17) at (4,-3) {17};
\node[tup, top] (n25) at (5,-3) {25};
\node[tup] (n4) at (1,-4) {4};
\node[tup] (n7) at (2,-4) {7};
\node[tup, trt] (n12) at (3,-4) {12};
\node[tlo, tcl] (n5) at (1,-5) {5};
\node[tsh] (n10) at (2,-5) {10};
\node[tsh] (n16) at (3,-5) {16};
\node[tsh, top] (n23) at (4,-5) {23};
\node[tup] (n9) at (1,-6) {9};
\node[tsh] (n14) at (2,-6) {14};
\node[tsh, top] (n19) at (3,-6) {19};
\node[tlo, tcl] (n15) at (1,-7) {15};
\node[tsh, tcl] (n21) at (2,-7) {21};
\node[tup] (n18) at (1,-8) {18};
\node[tup, top] (n24) at (2,-8) {24};
\foreach \b in {n1, n2, n3, n4, n5, n9, n15, n18}
  {\draw[ttr] (n0.east) -- (0.5,-4) |- (\b.west);}
\foreach \a/\b in {n2/n8, n8/n13, n8/n20, n20/n22, n3/n6, n6/n11, n11/n17, n17/n25,
                   n4/n7, n7/n12, n5/n10, n10/n16, n16/n23, n9/n14, n14/n19, n15/n21, n18/n24}
  {\draw[ttr] (\a) -- (\b);}
\node[tlab] at (5.6,0)  {lower bound: the chains $Q_n$ become Delaunay triangulations};
\node[tlab] at (5.6,-1) {upper bound: the form of the chains with the largest ratio};
\node[tlab] at (5.6,-2) {upper bound: the same question, after a return to node 8};
\node[tlab] at (5.6,-3) {upper bound: local maxima of the ratio};
\node[tlab] at (5.6,-4) {upper bound: a potential for chains near the $Q_n$};
\node[tlab] at (5.6,-5) {lower bound, then both bounds: distances on a union of disks};
\node[tlab] at (5.6,-6) {upper bound: the number of disks that a violation needs};
\node[tlab] at (5.6,-7) {\textbf{search for a stretch factor above $U_{*}$, then the upper bound $U_{*}$}};
\node[tlab] at (5.6,-8) {upper bound: prices at gate crossings};
\begin{scope}[shift={(0,-9.35)}]
\node[tlo, minimum size=3.5mm] at (0,0) {}; \node[tlab] at (0.2,0) {lower bound};
\node[tup, minimum size=3.5mm] at (3.9,0) {}; \node[tlab] at (4.1,0) {upper bound};
\node[tsh, minimum size=4.7mm] at (6.5,0) {}; \node[tlab] at (6.72,0) {both};
\node[tup, tcl, minimum size=3.5mm] at (0,-0.85) {}; \node[tlab] at (0.2,-0.85) {used by the closing claim};
\node[tup, top, minimum size=3.5mm] at (3.9,-0.85) {}; \node[tlab] at (4.1,-0.85) {open at closure};
\node[tup, trt, minimum size=3.5mm] at (6.5,-0.85) {}; \node[tlab] at (6.74,-0.85) {followed by a return};
\end{scope}
\end{tikzpicture}
\caption{The research tree of the later of the two campaigns in relay.}
\label{fig:tree-relay}
\end{figure}
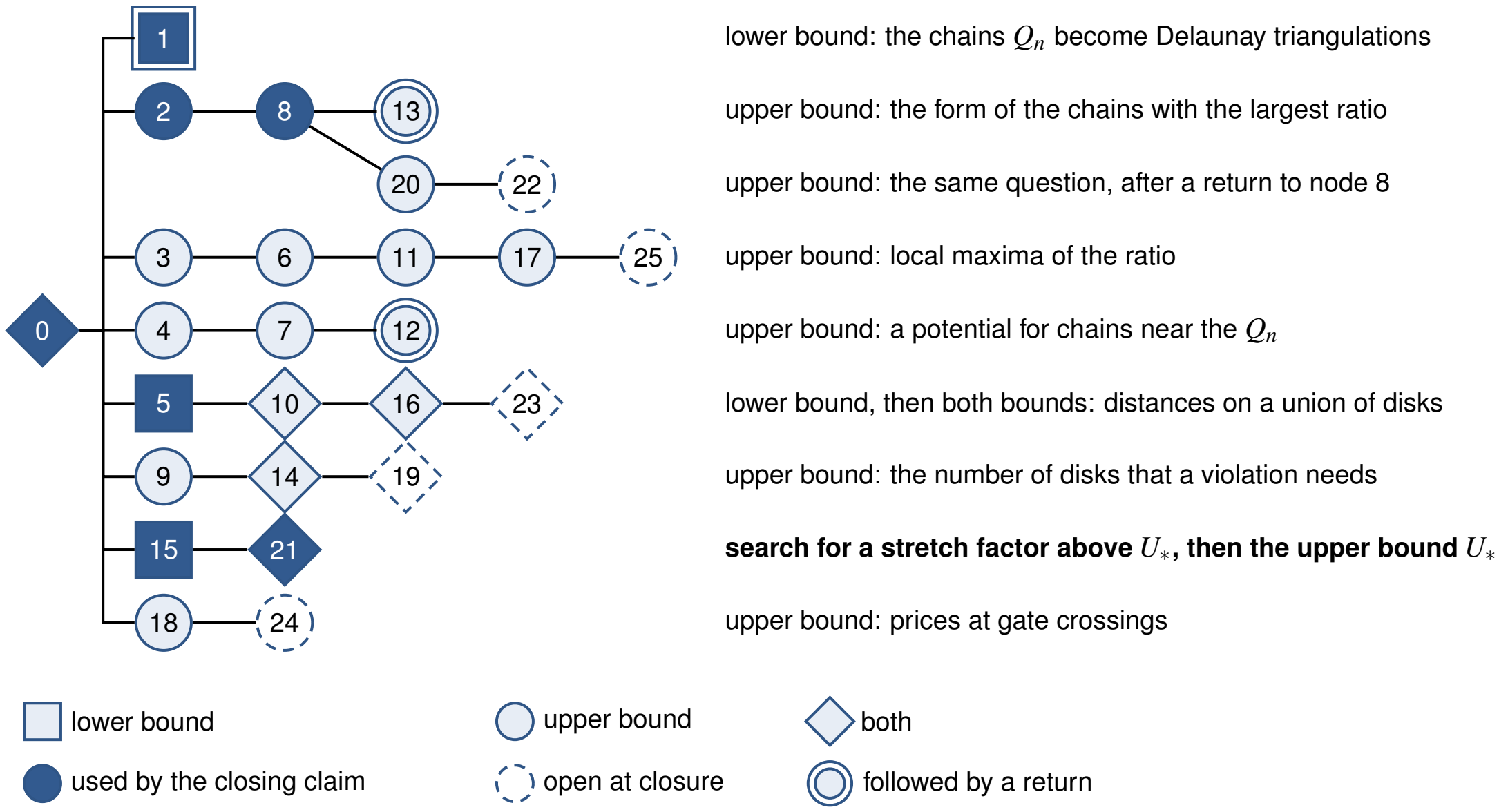

The campaign built a tree of 25 claims on nine routes (\cref{fig:tree-relay}). Claim 1 settled the lower bound. For each chain $Q_n$ with $n\ge 2$, it places points on the arcs of the chain and fills the region outside the disks with the vertices of a hexagonal grid, and it proves that the stretch factors of the resulting Delaunay triangulations approach $P_n/L_n$. Claim 21 proved the upper bound and closed the question. It assigns a price to each point where the segment between the two ends of a chain crosses a gate, and it proves that these prices pay for the whole path of every chain.

\paragraph{The campaign from a single claim} This campaign received the first of the three claims and the two papers with the lower bounds~\cite{xiazhang2011,bose2011}. Its closure condition asks for direct proofs of both bounds, \emph{``without passing through multi-disk chains or circular-arc ladder models''}, and for point sets in general position in the lower bound. The problem permits the geometry of a single triangle and its circumcircle, the inequality $\alpha+\alpha'\le\pi$ for the two angles opposite an edge, and the lifting of the points to a paraboloid. It also suggests a direction for each bound. For the upper bound, it suggests to follow the segment between two points through the triangles and to compare a quantity on the crossed edges, and it names no such quantity.

The campaign built a tree of 43 claims on ten routes, and the first route that it opened built the proof of the upper bound. Claims 1, 4 and 8 proved the bounds 1.782, 1.625 and 1.5975 with explicit quantities. Claims 12, 18, 24 and 32 determined which bounds such quantities can prove, and claim 37 gave a function that proves the bound $\Ustar$. Claim 2 proves the lower bound, and claim 3 proves that every Delaunay triangulation can be approximated by the Delaunay triangulation of a point set in general position, so that the two suprema agree. Claims 39 and 42 prove that no finite point set attains $\Ustar$.

\paragraph{Settings} The agents of the earlier campaign used the language model GPT-6 Astra of OpenAI, and the agents of the other two campaigns used GPT-6.3 Astra. All three campaigns ran at the reasoning effort \texttt{max} through the Codex command-line client~\cite{codex2025}.

\section{Details of the question loop}
\label{app:questions}

\paragraph{Preparing a topic} Before the loops start, \sysname\ prepares the topic from the paragraph of the user. Three agents survey the literature independently of one another, starting from practice, from theory and from outside the field. A further agent compiles the surveys into a summary of the topic and a map, which lists directions for questions and records where the surveys disagree. Another agent then criticises this draft point by point, and the draft is revised once.

\end{document}